\documentclass[11pt]{article}
\usepackage[T1]{fontenc}
\usepackage{lmodern}
\usepackage[letterpaper,textwidth=6.1in,textheight=8.85in,centering]{geometry}
\usepackage{amsmath,amssymb,mathtools,amsthm}
\usepackage{microtype,graphicx}
\usepackage[round,authoryear]{natbib}
\usepackage{xurl}
\usepackage{xcolor}
\definecolor{navy}{RGB}{22,61,99}
\usepackage[colorlinks,allcolors=navy,bookmarksnumbered,pdfusetitle]{hyperref}
\hypersetup{bookmarksopen=true,bookmarksopenlevel=1}

\newtheorem{theorem}{Theorem}
\newtheorem{lemma}[theorem]{Lemma}
\newtheorem{proposition}[theorem]{Proposition}
\newtheorem{corollary}[theorem]{Corollary}
\newcommand{\HH}{\mathcal H}
\newcommand{\TT}{\mathbb T}
\newcommand{\R}{\mathbb R}
\newcommand{\E}{\mathbb E}
\newcommand{\cP}{\mathcal P}
\newcommand{\norm}[1]{\lVert#1\rVert}
\title{Bounded Cumulative Regret of GP-UCB at Critical Mat\'ern Smoothness}
\author{Yi Liu}
\date{}
\begin{document}
\makeatletter
\begin{center}
  {\LARGE\bfseries Bounded Cumulative Regret of GP-UCB\\at Critical Mat\'ern Smoothness\par}
  \vspace{.7em}
  {\large\@author\par}
  \vspace{.15em}
  {York University\par}
\end{center}
\makeatother
\begin{abstract}
We prove that the Gaussian process upper confidence bound rule
(GP-UCB) incurs bounded cumulative regret in noiseless optimization
at the critical Mat\'ern smoothness \(\nu=d\). For a fixed kernel
\(k\) on \([0,1]^d\) and objectives in the radius-\(B\) ball of its
reproducing kernel Hilbert space, GP-UCB with multiplier \(B\)
incurs at most \(C_{d,k}B\) regret over an infinite run. This matches
the minimax lower bound for the first query alone, up to a constant.
Summing the usual bounds on prediction uncertainty gives a logarithmic
dependence on the horizon. We remove this factor by exploiting the
fact that the losses at all queries are values of a single nonnegative
function. Local polynomial approximations of this function control
the total loss across spatial scales. For \(d\ge2\), we also exhibit
an affine objective on which exact expected improvement with the
same kernel, a fixed zero-mean prior and zero nugget finds the
maximum in finite time yet incurs linear cumulative regret from
every fixed nonempty finite initial design.
\end{abstract}

\section{Introduction}
When an optimization procedure selects operating conditions, the
loss from a suboptimal choice is incurred even if its performance
is measured exactly. A query at \(x\) reveals the value of an
unknown function \(f\) and incurs the loss \(f^*-f(x)\), where
\(f^*\) is the maximum of \(f\). Finding a maximizer eliminates
the loss of the best observation. The cumulative regret also
accounts for the cost of continuing to explore.

We study the Gaussian process upper confidence bound rule
(GP-UCB) for objectives in the radius-\(B\) ball of the
reproducing kernel Hilbert space (RKHS) of a fixed Mat\'ern
kernel \(k\) on \(Q=[0,1]^d\). Given the values at previous
queries, GP-UCB maximizes the interpolant plus \(B\) times the
posterior standard deviation \citep{srinivas,lyu}. The usual
analysis bounds each loss by twice this uncertainty bonus.
At smoothness \(\nu=d\), the resulting bound on cumulative
regret grows logarithmically with the number of queries.

We show that at this critical smoothness the total loss over
an infinite run satisfies
\[
 \sum_{t=1}^{\infty}\bigl(f^*-f(x_t)\bigr)\le C_{d,k}B
\]
uniformly over the ball and all choices among maximizers of the
GP-UCB score (Theorem~\ref{thm:critical}). For any policy, even a
randomized one, some objective in the ball forces expected loss
of order \(B\) on the first query alone. Thus GP-UCB attains the
minimax order in every dimension.

\citet[Sec.~4.4, Eq.~(3)]{vakili} conjectured a logarithmic upper
bound at \(\nu=d\).
\citet[Thm.~1]{iwazaki} proved an \(O(\log^2 T)\) bound for
noiseless GP-UCB using an information gain estimate that assumes
uniformly bounded eigenfunctions. Table~1 of that paper distinguishes
the proved constant lower bound from a conjectured logarithmic
lower bound. Our result rules out a logarithmic minimax lower bound
in this model.

The logarithmic upper bound follows from estimates of
\citet[Lem.~4.2 and Prop.~6.2]{vp}. For any sequence of \(T\)
queries, the posterior standard deviations at the selected points
are evaluated just before the respective observations. After
rescaling the kernel and bounding the first term by the prior
standard deviation, the \(j\)th largest of these values is
\(O_{d,k}(j^{-\nu/d})\). Summing gives the optimal regret orders
\(BT^{1-\nu/d}\) for \(\nu<d\) and \(B\) for \(\nu>d\).
At \(\nu=d\) the sum is harmonic.

In one dimension \citet[Thm.~4]{singh} stated the minimax order
\(B\) for a Besov ball containing the critical Mat\'ern ball
after a fixed change of radius. The critical Mat\'ern ball has
no common Lipschitz constant. In higher dimensions the critical
smoothness lies outside the range of that result
(Appendix~\ref{sec:policy}). Even in one dimension the minimax
order alone leaves open the behavior of GP-UCB.

The ranked uncertainty bound treats the query locations as
arbitrary. GP-UCB chooses them using the same objective whose
values determine the losses. In Section~\ref{sec:critical} we
assign each positive loss to a dyadic cube containing the query,
with volume proportional to the loss divided by \(B\).
Maximization of the GP-UCB score and local polynomial approximation
bound the number of assignments to each cube. This still allows
a loss of order \(B\) at every spatial scale.

To sum over scales, we use the nonnegativity of the gap function
\(g=f^*-f\). Its local approximation errors are summable over all
dyadic cubes. On assigned cubes \(C\) with
\(\max_C g\le DB|C|\) for a fixed \(D\), we bound the loss
using the average of \(g\) on \(C\). Each point \(x\) with positive
gap contributes only through cubes of volume at least
\(g(x)/(DB)\). As their volumes decrease geometrically,
the contributions at \(x\) sum to \(O(B)\) before integration.
On the remaining cubes with small approximation error, \(g\)
stays too large on a subcube of fixed relative volume for any
finer cube inside it to receive an assignment. Bounded overlap
of these subcubes bounds the total volume of the corresponding
assigned cubes.

The choice of acquisition rule matters even after a maximizer has
been found. For fixed-prior expected improvement (EI),
\citet[Thm.~6.3]{vp} bound the loss of the best observation by
\(O(N^{-\nu/d})\) after \(N\) additional queries from a fixed
initial design. For cumulative regret, \citet[Thm.~3.3]{wangnugget}
give a linear lower bound for zero-nugget EI in dimension one
at \(\nu=5/2\), starting at the optimum of an objective with a
quadratic gap.

At \(\nu=d\ge2\) we exhibit an affine objective on which GP-UCB
and exact EI have bounded and linear cumulative regret,
respectively, from every common nonempty finite initial design
(Corollary~\ref{cor:separation}). With a fixed zero-mean prior
and zero nugget, EI reaches the maximum in finite time.
Nevertheless, our bounds on the number of visits near the
maximizer show that a positive fraction of its queries remain
outside a fixed neighborhood (Theorem~\ref{thm:ei}).

GP-UCB retains bounded regret under summable errors in maximizing
its score (Section~\ref{sec:stability}). For errors in the function
evaluations, which change the interpolant itself, we analyze a
separate local polynomial interpolation policy.

\section{GP-UCB and expected improvement}\label{sec:model}

Let \(Q=[0,1]^d\) with \(d\ge1\). A policy sequentially selects \(x_t\in Q\) and observes \(f(x_t)\) exactly. Its cumulative regret is
\begin{equation}\label{eq:loss}
 R_T(\pi,f)=\sum_{t=1}^T \{f^*-f(x_t)\},\qquad f^*=\max_{x\in Q}f(x).
\end{equation}
A policy may use internal randomness independent of \(f\). For a function class \(\mathcal F\) the minimax regret is \(\inf_\pi\sup_{f\in\mathcal F}\E_\pi R_T(\pi,f)\), where the expectation is over this randomness and is redundant for deterministic policies.

Let \(k\) be the restriction to \(Q\) of a stationary isotropic
Mat\'ern kernel on \(\R^d\) with fixed positive amplitude and length
scale. In a fixed Fourier convention its spectral density is
\(S(\omega)=c(a^2+|\omega|^2)^{-\nu-d/2}\) for \(a,c>0\).
Write \(\HH\) for its reproducing kernel Hilbert space, \(k_x=k(x,\cdot)\),
and suppose \(\norm f_{\HH}\le B\) with \(B>0\) known.
Both acquisition rules use the same two functions of the data.
Before trial \(t\), let \(P\) be the orthogonal projection onto the
span of \(k_{x_i}\) for \(i<t\), with \(P=0\) at the first trial.
The query locations determine \(P\) and the noiseless posterior
standard deviation \(\sigma\) \citep[Prop.~3.10]{kanagawareview}.
The observed values determine the minimum-norm interpolant \(m=Pf\)
in this span, since \(m(x_i)=f(x_i)\) for every \(i<t\).
GP-UCB selects
\begin{equation}\label{eq:ucb}
x_t\in\arg\max_{x\in Q}\{m(x)+B\sigma(x)\},\quad
 \sigma(x)=\norm{(1-P)k_x}_{\HH}.
\end{equation}

Continuity on the compact cube ensures existence of a maximizer.
The prediction error is at most \(B\sigma(x)\), by Cauchy--Schwarz
applied to \((1-P)k_x\) and \(f\). At a selected point the score
is at least \(f^*\), so the loss is at most \(2B\sigma(x_t)\).

\begin{theorem}[Fixed GP-UCB at critical smoothness]\label{thm:critical}
Fix $d\ge1$ and a Mat\'ern kernel of smoothness $\nu=d$ as in the model.
There is a constant $C_{d,k}<\infty$ such that, for every $B>0$, every
fixed $f\in\HH$ with $\norm f_{\HH}\le B$, and every infinite sequence
of choices satisfying \eqref{eq:ucb},
\[
 \sup_{T\ge1}R_T=\sum_{t=1}^\infty(f^*-f(x_t))\le C_{d,k}B.
\]
The constant does not depend on the horizon, the function, a minimum
positive gap, or the choices among maximizers. The statement is pathwise
if those choices are randomized.
\end{theorem}

For fixed \(k\), the minimax lower bound for the first query alone
(Appendix~\ref{sec:lower}) matches the upper bound for the entire
run up to constants. Theorem~\ref{thm:extension} shows how this
comparison depends on the length scale. For inverse length scale
\(a\ge1\), both the minimax regret and the worst-case regret of
GP-UCB have order \(B\sqrt{k(0,0)}\min\{T,a^d\}\).
Thus a bound uniform in the horizon can still grow rapidly with
the inverse length scale.
Appendix~\ref{sec:pair} gives a separate two-query argument for
low smoothness, with extensions to polytopes and the flat torus.

At \(\nu=d\), after observing \(f\) at any \(n_0\) initial points, GP-UCB incurs
at most \(C_{d,k}B\) in \emph{subsequent} regret. The proof in
Section~\ref{sec:critical} assigns only the later queries to cubes
(Lemma~\ref{lem:criticalvisits}). The initial points still enter
the past projection. Their losses contribute at most
\(2n_0B\sqrt{k(0,0)}\) separately.

\subsection{Visits near a maximizer under expected improvement}\label{sec:ei}

At a previously observed point the interpolant equals the observed
value and the posterior standard deviation is zero. At every
unobserved point the Gaussian predictive distribution assigns
positive probability to an improvement, even if the best observation
is already optimal. For fixed-prior EI, \citet{vb} establish density
of the sequence under their assumptions. Density alone leaves open
the fraction of queries outside a neighborhood of the maximizer,
which determines how often EI incurs a loss bounded away from zero
when the maximizer is unique.

After \(n_0\ge1\) initial observations, write
\(b_{t-1}=\max_{i<t}f(x_i)\) for the best value observed before
round \(t>n_0\). With \(m,\sigma\) computed from all previous
queries as in \eqref{eq:ucb}, EI selects
\begin{equation}\label{eq:ei}
 x_t\in\arg\max_{x\in Q} I_t(x),\qquad
 I_t(x)=\E[(m(x)+\rho B\sigma(x)Z-b_{t-1})_+],
 \quad Z\sim N(0,1).
\end{equation}
We maximize \(I_t\) exactly at every round, with a fixed zero-mean
prior of covariance \((\rho B)^2 k\), \(\rho>0\), zero nugget and
no stopping rule. The expectation is over \(Z\) alone. The objective
is deterministic and the observations are exact.

\begin{theorem}[Visits near a maximizer under EI]\label{thm:ei}
Let \(d\ge1\), \(\nu>1\) and \(\norm f_{\HH}\le B\). Suppose that
for some \(u\in Q\), \(b>0\) and \(1\le\gamma<\nu\),
\[
 f(u)-f(x)\ge bB\norm{x-u}_\infty^\gamma\qquad(x\in Q).
\]
Let \(N_T(\delta)=\#\{n_0<t\le T:\norm{x_t-u}_\infty\le\delta\}\).
Every sequence satisfying \eqref{eq:ei} after the initial design
obeys the following bounds for \(T>n_0\) and \(0<\delta\le1\).

If \(\gamma=1\), the initial design is arbitrary and
\begin{equation}\label{eq:eivisits}
 cT\delta^p-n_0-1\le N_T(\delta)\le C(1+T\delta^p),
 \qquad p=d(1-1/\nu).
\end{equation}
If \(1<\gamma<\nu\) and the initial design contains \(u\), then
\begin{equation}\label{eq:eipower}
 N_T(\delta)\le C\big(\log(2T)+T\delta^{d(1-\gamma/\nu)}\big).
\end{equation}
The constants depend only on \(d,k,\rho,b,\gamma\).
In both cases \(R_T\asymp BT\) as \(T\to\infty\) for fixed \(n_0\),
uniformly over the allowed initial points and all choices among
maximizers of EI.
\end{theorem}

For fixed \(n_0\), either upper bound forces at least \(T/2\)
post-initial queries outside a sufficiently small fixed neighborhood
of radius \(\delta\) for all large \(T\). Each costs at least
\(bB\delta^\gamma\).

For \(\gamma=1\), differentiability at \(\nu>1\) forces \(u\) to
be a vertex of \(Q\), since movement in both directions along a
coordinate would contradict linear gap growth. The bounds in
\eqref{eq:eivisits} match up to constants once \(T\delta^p\)
exceeds a sufficiently large multiple of \(n_0+1\).
Every infinite run reaches \(u\) in finite time, so the loss of
the best observation eventually vanishes. In the affine example
below, even a single initial point can delay the first visit
beyond any prescribed horizon (Appendix~\ref{sec:eiexcept}).

\begin{corollary}[Separation from a common initial design]\label{cor:separation}
For \(\nu=d\ge2\), fix a sufficiently small \(c_1=c_1(d,k)>0\)
and let \(f(x)=-c_1 B\sum_{j=1}^d x_j\).
After any fixed \(n_0\ge1\) initial queries, use either \eqref{eq:ucb}
or \eqref{eq:ei} with fixed \(\rho>0\). The subsequent losses satisfy
\[
 \sum_{t=n_0+1}^T(f^*-f(x_t))=
 \begin{cases}
 O_{d,k}(B) & \text{for GP-UCB},\\
 \Theta_{d,k,\rho}(BT) & \text{for EI as }T\to\infty .
 \end{cases}
\]
\end{corollary}
\begin{proof}
A smooth compactly supported extension puts \(f\) in the ball
for the stated choice of \(c_1\). The bound following
Theorem~\ref{thm:critical} applies to GP-UCB. For EI, the gap is at
least \(c_1B\norm{x}_\infty\), so \eqref{eq:eivisits} applies
with \(u=0\) and \(p=d-1\). Fix \(\delta>0\) so small that
\(C\delta^{d-1}<1/4\). For all sufficiently large \(T\) at least
\(T/2\) subsequent queries then lose at least \(c_1B\delta\)
each. Every loss is at most \(d c_1 B\).
\end{proof}

For \(\gamma=1\), the exponent in the visit count reflects the
resolution needed at distance \(\delta\) from the optimum.
At the center \(y\) of an unobserved ball of radius \(h\),
a bump supported in the ball gives \(\sigma(y)\ge c h^\nu\).
If \(\norm{y-u}_\infty\le\delta\), the Lipschitz bound on \(f\)
therefore gives \((f^*-f(y))/(B\sigma(y))\le C\delta/h^\nu\).
In the covering argument a query with gap at least \(cB\) and
width at most \(CT^{-\nu/d}\) has the corresponding ratio at
least \(c'T^{\nu/d}\). Balancing the two scales gives
\(h=(\delta T^{-\nu/d})^{1/\nu}\) and
\((\delta/h)^d=T\delta^p\).
Appendix~\ref{app:ei} proves the corresponding covering bound
(Proposition~\ref{prop:eifrequency}) and limits repeated queries
at this resolution. At radii where \(T\delta^p\) is bounded, an
approximation anchored at \(u\) controls all smaller radii at once.

For the quadratic example of \citet{wangnugget}, their intermediate
estimates already imply the shrinking-radius upper bound in
\eqref{eq:eipower} (Appendix~\ref{sec:eiexamples}).
Theorem~\ref{thm:ei} extends this estimate to general gap powers
and dimensions under its initialization condition. For a linear
gap it gives matching bounds from arbitrary initial designs. The zero-nugget
assumption matters here. For their version of EI with a fixed
positive nugget, \citet[Thm.~4.5]{wangnugget} prove sublinear
cumulative regret for Mat\'ern kernels with \(\nu>1/2\) under
the assumptions of that theorem.

\begin{figure}[tbp]
\centering
\includegraphics[width=\linewidth]{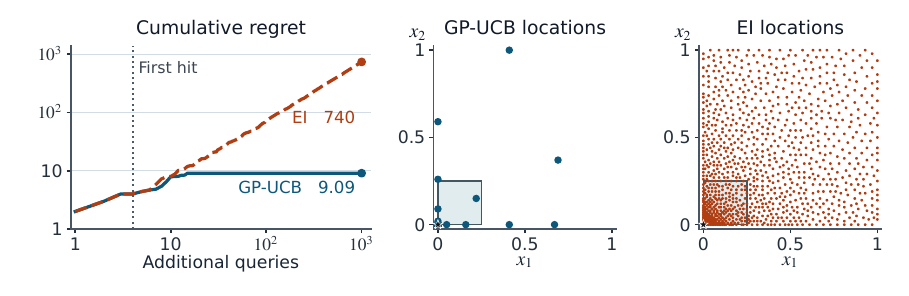}
\caption{Grid search for the affine objective of Corollary~\ref{cor:separation}.
The left panel gives cumulative regret after the initial evaluation. Both rules first attain the maximum on the fourth additional query. The maps show all subsequent locations, with repeated visits superimposed. The star marks the maximizer and the shaded square is \([0,1/4]^2\).}
\label{fig:queries}
\end{figure}

Figure~\ref{fig:queries} compares the rules on \(f(x)=-x_1-x_2\), starting
at \((0.2,0.4)\) and maximizing each score on the same grid of mesh \(0.01\).
The two rules make the same first four queries after initialization, reaching the maximizer on the fourth. The best observed loss then remains zero,
but of the next 996 queries, six for GP-UCB and 756 for EI fall outside
\([0,1/4]^2\). The cumulative losses over all \(10^3\) additional queries
are \(9.09\) and approximately \(740\), respectively.
Appendix~\ref{app:grid-ei} gives the kernel and grid comparisons.

\section{Summing losses across spatial scales}\label{sec:critical}\label{sec:approx}
At \(\nu=d\) two estimates enter the proof of Theorem~\ref{thm:critical}.
First, on a cube of side \(h\), a polynomial of fixed degree
approximates the gap \(g=f^*-f\) with error at most a constant times \(Bh^d\).
Summing this uniform bound gives \(O(B)\) for the total error
over the \(h^{-d}\) cubes of a partition. Keeping the local
Sobolev seminorm in the bound reduces the sum to \(O(Bh^{d/2})\),
which is summable over dyadic scales.

Second, even an exact polynomial approximation can leave a large
gap at a query point. We assign each positive loss to a cube whose
volume is proportional to that loss divided by \(B\). Maximization
of the GP-UCB score bounds the number of assignments per cube.
We use this limit together with nonnegativity of \(g\) to sum the contributions
of the polynomial approximations themselves.

\subsection{Local approximation}
We give the local estimate for Sobolev spaces so that it also
applies to the interpolation policy in Appendix~\ref{sec:policy}.
Here \(p\) denotes the integrability exponent.

Fix \(1<p<\infty\) and \(s>d/p\), and write \(\nu=s-d/p\). We use the continuous representative of each function in the ball
\(\mathcal F_{s,p}(B)=\{f:\norm f_{W^{s,p}(Q)}\le B\}\).
Here \(W^{s,p}\) is the usual integer-order Sobolev space for integral \(s\) and the Sobolev--Slobodeckij space otherwise. These choices coincide with the Hilbert--Sobolev restriction space up to equivalent norms when \(p=2\).

For \(p=2\) and \(s=\nu+d/2\), the squared full-space RKHS norm is proportional to
\[
 \int_{\R^d} |\widehat f(\omega)|^2 (a^2+|\omega|^2)^{\nu+d/2}\,d\omega .
\]
Indeed the weight is proportional to $1/S(\omega)$, hence comparable to $(1+|\omega|^2)^s$. Bounded Sobolev extension
and restriction give equivalent norms on the cube
\citep[Lemmas~1--3]{bull}. See also \citet{kanagawareview}.
Throughout, constants may depend on the fixed space or kernel.

Write \(\mathcal D_l\) for the dyadic cubes of side \(2^{-l}\) in \(Q\).
We use closed cubes when taking suprema. For a unique assignment of
a point to a cube, use half-open intervals and include the outer endpoint
on each axis. In the critical Mat\'ern case take \(s=3d/2\) and \(p=2\).

In this section \(m\) denotes a polynomial degree. Let \(m=\lceil s\rceil-1\), let \(\cP_m\) be polynomials on \(\R^d\) of total degree at most \(m\), and put \(K=\dim\cP_m=\binom{d+m}{d}\). For a cube \(C\) of side \(h\) set \(e_C(f)=\inf_{P\in\cP_m}\norm{f-P}_{\infty,C}\). Write \(E_C(f)\) for the joint order-\(s\) Sobolev seminorm on its interior. For integer \(s\), take the \(\ell^p\) sum of the \(L^p(C)\) norms of its order-\(s\) derivatives. For \(s=m+\theta\), \(0<\theta<1\), take the same \(\ell^p\) norm of the Slobodeckij seminorms of the order-\(m\) derivatives. Thus the sum of their \(p\)th powers gives \(E_C(f)^p\). Both choices ignore polynomial components in \(\cP_m\).

\begin{lemma}\label{lem:approx}
For every \(f\in W^{s,p}(Q)\) and every dyadic cube \(C\) of side \(h\),
\[
\begin{gathered}
e_C(f)\le J h^{s-d/p}E_C(f),\\
\sum_{C\in\mathcal D_l}E_C(f)^p\le \norm f_{W^{s,p}(Q)}^p ,
\end{gathered}
\]
where \(\mathcal D_l\) is the full dyadic partition at depth \(l\) and \(J\) depends only on \(d,s,p\).
\end{lemma}

This is the local polynomial approximation principle of \citet{dupscott}.
We give the rescaling and the fractional-order argument in
Appendix~\ref{sec:localproof}. For the critical kernel, the first
estimate controls the error on a single cube. Over a full level,
Cauchy--Schwarz bounds the sum of the local seminorms by the global
Sobolev norm times the square root of the number of cubes.
We absorb the constant in the equivalence of norms into \(J\).

\begin{lemma}[Local approximation and its sum over scales]\label{lem:criticalapprox}
There is $J=J_{d,k}<\infty$ such that, for every $u\in\HH$ and every
dyadic cube $C$ of side $h$,
\begin{equation*}
 e_C(u)\le J h^d\norm u_{\HH},\qquad
 \sum_{C\in\mathcal D_n}e_C(u)
 \le J\norm u_{\HH}2^{-nd/2}.
\end{equation*}
Consequently $\sum_{n\ge0}\sum_{C\in\mathcal D_n}e_C(u)
\le J\norm u_{\HH}/(1-2^{-d/2})$.
\end{lemma}

\begin{proof}
Apply Lemma~\ref{lem:approx} with \(s=3d/2\) and \(p=2\). The first
estimate follows by bounding the local seminorm by the global norm.
For the second, write \(J_0\) for the approximation constant in the
Sobolev norm. Cauchy--Schwarz gives

\[
\begin{gathered}
\sum_{C\in\mathcal D_n}e_C(u)\\
\le J_0 2^{-nd}(2^{nd})^{1/2}
       \Bigl(\sum_{C\in\mathcal D_n}E_C(u)^2\Bigr)^{1/2}
 \le J\norm u_{\HH}2^{-nd/2}.
\end{gathered}
\]
The single-cube bound follows as well, and summing the geometric
series proves the last assertion.
\end{proof}

\subsection{The number of losses assigned to a cube}\label{sec:gp}
At \(\nu=d\), put \(s=3d/2\) and \(p=2\) in the preceding
definitions. For each positive loss \(\Delta_t=f^*-f(x_t)\) choose
a cube \(C_t\) containing \(x_t\) whose volume is a small constant
multiple of \(\Delta_t/B\), up to dyadic rounding. This assignment
uses the unknown gap only in the analysis.

\begin{lemma}[A uniform bound on assigned visits]\label{lem:criticalvisits}
For every execution of \eqref{eq:ucb} at $\nu=d$, its positive-regret
queries can be assigned to dyadic cubes so that each cube receives at
most $N=7dK$ queries and each assigned query satisfies
$f^*-f(x_t)\le AB|C_t|$. The constant $A$ depends only on $d,k$,
and the assignment does not depend on the horizon. The same
conclusion holds for the queries made by \eqref{eq:ucb} after
any finite sequence of initial observations, with the same \(N,A\).
\end{lemma}

The one-step loss bound gives a lower bound on the uncertainty at
each chosen point. To control how many such points can lie in a cube,
we also need an upper bound on the uncertainty at a \emph{later}
point, computed before the earlier query. We obtain this comparison
on a bounded number of consecutive blocks. Within each block, local
polynomial approximation then bounds the number of queries with
comparable losses on the cube.

\begin{proof}[Proof of Lemma~\ref{lem:criticalvisits}]

Write $P_{t-1}$ for the past projection, $m_{t-1}=P_{t-1}f$,
$\sigma_t(x)=\norm{(1-P_{t-1})k_x}_{\HH}$, and
$\Delta_t=f^*-f(x_t)$. The confidence inequality
$|f(x)-m_{t-1}(x)|\le B\sigma_t(x)$ implies that the maximal
acquisition is at least $f^*$. Every GP-UCB query at a zero-width point therefore
has $\Delta_t=0$, in particular any repeated GP-UCB query.
When $s_t=\sigma_t(x_t)>0$, set
\[
 u_t=(1-P_{t-1})k_{x_t}/s_t,
 \qquad z_t=\langle f,u_t\rangle_{\HH}/B;
\]
set $u_t=z_t=0$ otherwise. The nonzero $u_t$ are orthonormal, so
$\sum_{t\le T}z_t^2\le1$ for every $T$.

For an arbitrary prefix of \(n_0\) initial observations, keep all
their kernel sections in the past projection. Use only indices
\(t>n_0\) in the assignment and the block partition below.
The corresponding nonzero directions remain orthonormal, so
\(\sum_{n_0<t\le T}z_t^2\le1\). The only comparisons of acquisition
values will be at times after initialization. Taking \(n_0=0\)
recovers the original setting.

Call $z_t^2$ the energy of trial $t$. At a later query $x_j$, the
usual prediction error bound $B\sigma_i(x_j)$ can cancel the entire
uncertainty bonus in the lower bound on the acquisition at time $i$.
If the energy from $i$ through $j$ is at most $1/4$, the prediction
error is at most half that bonus. For a fixed finite prefix, greedily
partition the time indices into maximal consecutive blocks of energy
at most $1/4$, treating an item of energy greater than $1/4$ as a singleton. Two adjacent blocks
have combined energy greater than $1/4$. Eight blocks would yield
four disjoint such pairs with energy greater than one. There are
therefore at most seven blocks.
If $i\le j$ are in one ordinary block, then $k_{x_j}$ belongs to the span through time $j$, giving
\[
 (1-P_{i-1})k_{x_j}=\sum_{t=i}^j u_t(x_j)u_t.
\]
Cauchy--Schwarz now yields
\begin{equation}\label{eq:blockresidual}
 |f(x_j)-m_{i-1}(x_j)|
 \le B\Bigl(\sum_{t=i}^jz_t^2\Bigr)^{1/2}
         \Bigl(\sum_{t=i}^ju_t(x_j)^2\Bigr)^{1/2}
 \le\tfrac B2\sigma_i(x_j).
\end{equation}
The expansion in the observed directions restricts this estimate to
query points in the same block, including the current point.

Suppose also $a<\Delta_i,\Delta_j\le2a$ for $a>0$. Optimism and
\eqref{eq:blockresidual} give $s_i>2a/(3B)$. Comparing the acquisition
at $x_i$ with that at $x_j$ gives
\[
 f(x_j)+\tfrac B2\sigma_i(x_j)
 \le f(x_i)+\tfrac{3B}2s_i,
 \qquad
 \sigma_i(x_j)\le6s_i.
\]
Only the non-strict maximizing inequality is used, so ties are
unrestricted.

Suppose $q=K+1$ such queries $t_1<\cdots<t_q$ in one ordinary block
lie in a cube $C$ of side $h$. The matrix
$U_{ij}=u_{t_i}(x_{t_j})/s_{t_i}$ is upper triangular with diagonal
one and all upper entries of absolute value at most six. Its lower
entries vanish by orthogonality to past kernel sections.
Lemma~\ref{lem:criticalapprox} supplies polynomials $q_i\in\mathcal P_m$
with $\norm{u_{t_i}-q_i}_{\infty,C}\le Jh^d$.
The matrix $V_{ij}=q_i(x_{t_j})/s_{t_i}$ has rank at most $K$ and
\[
 \max_{i,j}|U_{ij}-V_{ij}|\le\eta:=3BJh^d/(2a).
\]
Take $Vc=0$ and $\norm c_\infty=1$. Then
$\norm{Uc}_\infty\le q\eta$. Back substitution gives
$|c_i|\le q\eta+6\sum_{j>i}|c_j|\le q\eta7^{q-i}$.
Consequently
\begin{equation}\label{eq:rankcontradiction}
 1\le(K+1)7^K\frac{3BJh^d}{2a}.
\end{equation}
A cube violating this inequality contains at most $K$ queries in
the block and gap interval. A large-energy singleton trivially has
the same upper bound.

Let $\kappa=\sqrt{k(x,x)}$ and $M_0=\max\{1,2\kappa\}$,
so $0\le\Delta_t\le M_0B$. Set $a_\ell=M_0B2^{-\ell}$ for
$\ell\ge1$. Each positive gap belongs to exactly one
$(a_\ell,2a_\ell]$.
Choose an integer $b_0\ge0$ satisfying
\[
 (K+1)7^K\frac{3J}{2M_0}2^{-db_0}\le\frac12.
\]
Assign a query in gap interval $\ell$ to its cube at depth
$n(\ell)=\lceil\ell/d\rceil+b_0$.
For this cube, $B|C|/a_\ell\le2^{-db_0}/M_0$, contradicting
\eqref{eq:rankcontradiction} if $K+1$ such queries occur in one
ordinary block. A depth corresponds to at most $d$ gap intervals,
and there are at most seven blocks. Thus each cube receives at most
$7dK$ queries in every finite prefix. Moreover
\[
 \Delta_t\le2M_0B2^{-\ell}
 \le AB|C_t|,\qquad A=M_0 2^{db_0+d},
\]
since $d\lceil\ell/d\rceil-\ell\le d-1$.
The gap assignment is independent of $T$. The prefix-wise count
therefore holds on the entire sequence. Arbitrarily small positive
gaps correspond to arbitrarily large finite depths; no minimum gap
or horizon-dependent truncation is imposed. The assignment is for
analysis and requires no additional information from the oracle.
\end{proof}

\subsection{Summation over the assigned cubes}

Each cube receives at most \(N\) assignments, each costing at most
\(AB|C|\). The volumes sum to at most one at each depth, but
assigned cubes at different depths may be nested. The next lemma
uses the values of \(g\) throughout each cube to control this
overlap. Its approximation hypothesis holds for \(g=f^*-f\)
because \(e_C(g)=e_C(f)\).

\begin{lemma}[Summation over dyadic cubes]\label{lem:charging}\label{lem:criticalcharge}
Fix \(d\ge1\) and a polynomial degree \(m\ge0\). Let \(g\in C(Q)\) be nonnegative and let
\[
\begin{gathered}
G_C=\max_C g,\qquad e_C(g)=\inf_{P\in\cP_m}\norm{g-P}_{\infty,C},\\
\mathcal D=\bigcup_{l\ge0}\mathcal D_l.
\end{gathered}
\]
Suppose \(B>0\), \(A,E\ge0\), and
\begin{equation}\label{eq:charging-error}
 \sum_{C\in\mathcal D}e_C(g)\le EB.
\end{equation}
For a finite or countable query sequence, assign each occurrence with \(g(x_t)>0\) exactly once to a cube \(C_t\in\mathcal D\). Assume
\begin{equation}\label{eq:charging-assignment}
\begin{gathered}
x_t\in C_t,\qquad g(x_t)\le AB|C_t|,\\
n_C:=\#\{t:C_t=C,\ g(x_t)>0\}\le N
\end{gathered}
\end{equation}
for a fixed integer \(N\ge1\). Repeated points count as separate occurrences; zero-gap queries need no assignment. There is a constant depending only on \(d,m,A,N,E\) such that \(\sum_tg(x_t)\le CB\). More explicitly, take polynomial constants \(M\ge1,L\ge0\) satisfying
\[
\begin{gathered}
\norm P_{\infty,C}\le M|C|^{-1}\int_C|P|,\\
\norm{\nabla P}_{\infty,C}\le Lh_C^{-1}\norm P_{\infty,C}.
\end{gathered}
\]
Set \(D=\max\{1,4A\}\) and choose an integer \(b_1\ge1\) with
\(17L\sqrt d\,2^{-b_1}/16\le1/4\). Then
\begin{equation}\label{eq:charging-bound}
 \sum_tg(x_t)\le NB\left\{
 \frac{MD}{1-2^{-d}}+A b_1 2^{db_1}+(M+17)E\right\}.
\end{equation}
Neither ancestry closure of the assigned cubes nor any order of their visits is required.
\end{lemma}
\begin{proof}
The polynomial constants exist by finite-dimensional norm equivalence on the unit cube and scaling. An optimal approximant on each closed cube exists because a bounded minimizing sequence in a finite-dimensional space has a convergent subsequence. Only cubes with \(n_C>0\) need to be considered, and they have \(G_C>0\).

First, cubes with \(e_C(g)\ge G_C/16\) cost at most
\[
 \sum_C n_CG_C\le16N\sum_Ce_C(g)\le16NEB.
\]
For the remaining cubes let \(P_C\) be an optimal approximant. Nonnegativity of \(g\) gives
\begin{equation}\label{eq:charging-average}
\begin{gathered}
G_C\le \norm{P_C}_{\infty,C}+e_C(g)\\
\le M|C|^{-1}\int_Cg+(M+1)e_C(g).
\end{gathered}
\end{equation}
Let \(\mathcal F\) be the remaining cubes with \(G_C\le DB|C|\). Away from the union of dyadic faces, cubes containing a fixed \(x\) form one chain. If \(g(x)>0\), every such cube in \(\mathcal F\) has \(|C|\ge g(x)/(DB)\). Hence the geometric series gives
\begin{equation*}
 g(x)\sum_{C\in\mathcal F:x\in C}|C|^{-1}
 \le\frac{DB}{1-2^{-d}}.
\end{equation*}
At \(g(x)=0\) every summand is zero. Sum \eqref{eq:charging-average} using Tonelli and \(|Q|=1\). The cost on \(\mathcal F\) is at most
\[
 NB\left\{\frac{MD}{1-2^{-d}}+(M+1)E\right\}.
\]

It remains to consider the family \(\mathcal H\) of assigned cubes with
\(e_C(g)<G_C/16\) and \(G_C>DB|C|\). At a maximum point \(y_C\in C\),
\(P_C(y_C)>15G_C/16\) and \(\norm{P_C}_{\infty,C}<17G_C/16\).
To bound the total volume of these cubes, we identify subcubes of fixed relative volume and show that their overlap is bounded. Choose a closed dyadic descendant \(W(C)\subset C\), exactly \(b_1\) levels below \(C\), that contains \(y_C\). Such a descendant exists also when \(y_C\) is on a face. For every \(z\in W(C)\),
\[
\begin{gathered}
|P_C(z)-P_C(y_C)|
 \le\frac{17}{16}L\sqrt d\,2^{-b_1}G_C\le\frac14G_C,\\
g(z)>\frac58G_C>AB|C|.
\end{gathered}
\]
No cube \(C'\subseteq W(C)\) can receive a positive-gap query: such a query would simultaneously have \(g(x_t)>AB|C|\) and
\(g(x_t)\le AB|C'|\le AB|C|\).

For a point off all dyadic faces, the cubes associated with witnesses containing that point form a chain. Take the shallowest such cube \(C_0\). Any other associated cube at least \(b_1\) levels below \(C_0\) would lie inside \(W(C_0)\), which was just excluded. Thus at most \(b_1\) witnesses cover the point, and
\begin{equation}\label{eq:charging-volume}
 \sum_{C\in\mathcal H}|C|
 =2^{db_1}\sum_{C\in\mathcal H}|W(C)|\le b_1 2^{db_1}.
\end{equation}
The query-point bound in \eqref{eq:charging-assignment} pays at most \(NAB|C|\) per such cube. Combining the three classes proves \eqref{eq:charging-bound}. All sums can first be restricted to finite families and then passed to the limit by nonnegativity.
\end{proof}

\begin{proof}[Proof of Theorem~\ref{thm:critical}]
Apply Lemma~\ref{lem:criticalcharge} to $g=f^*-f$ and the assignment
in Lemma~\ref{lem:criticalvisits}. Since constants belong to
$\mathcal P_m$, $e_C(g)=e_C(f)$; no norm bound on $g$ is needed.
Lemma~\ref{lem:criticalapprox} gives
$E=J/(1-2^{-d/2})$. With $N=7dK$ and the fixed $A$ above,
\eqref{eq:charging-bound} gives the following admissible constant
in Theorem~\ref{thm:critical}:
\begin{equation*}
 C_{d,k}=N\left[
 \frac{MD}{1-2^{-d}}+Ab_1 2^{db_1}+(M+17)E\right].
\end{equation*}
Here \(M,D,b_1\) are chosen as in Lemma~\ref{lem:charging}.
The constant is independent of \(f,B,T\) and all tie choices.
For an arbitrary initial design, apply the same two lemmas to
the post-initial queries alone. All bounds pass from finite
prefixes to the infinite sum by nonnegativity.
\end{proof}

The same argument bounds the total volume of the assigned cubes
with large gaps. If \(e_C(g)\le JB|C|\) on every assigned cube, take
\(D>\max\{16J,2A\}\). Every cube receiving a positive-gap query
with \(G_C>DB|C|\) then has \(e_C(g)<G_C/16\). Its family satisfies
\eqref{eq:charging-volume}. Unvisited cubes play no role in this
volume bound.

The threshold in \eqref{eq:rankcontradiction} can be very small
in high dimension. The theorem keeps \(d\) and the kernel fixed.

\section{Stability under inexact maximization}\label{sec:stability}
An approximate maximizer of the GP-UCB score can incur an
additional loss on the current round and change which regions
remain unexplored on later rounds. We measure the accuracy of
maximization by comparing scores at the same history. Keep exact observations
and $\nu=d$. Write $m_{t-1}$ and $\sigma_t$ for the interpolant
and uncertainty computed from the actual past queries, and set
\[
 U_t(x)=m_{t-1}(x)+B\sigma_t(x),\qquad
 D_t=\max_Q U_t-U_t(x_t).
\]
The one-step regret bound becomes \(f^*-f(x_t)\le
D_t+2B\sigma_t(x_t)\). Summing this bound directly would again
introduce a logarithmic dependence on the horizon.

Allow any choices with $D_t\le\varepsilon_t$, where
$\varepsilon_t\ge0$. For $0<\eta\le1$, let $W_T(E,\eta)$ be the
supremum of regret over the native ball and all executions satisfying
$D_t\le\eta B$ and $\sum_{t\le T}D_t\le E$.

\begin{theorem}[Acquisition error budget]\label{thm:acquisition}
Fix $d,k$ as in Theorem~\ref{thm:critical}, and $B>0$.
There are positive constants $c,C,C_0$ depending only on $d,k$
such that for every objective in the ball, every approximate
execution and every integer $T\ge1$,
\[
 R_T\le E_T+CB\log(2+E_T/B),
 \qquad E_T=\sum_{t\le T}\varepsilon_t .
\]
In particular summable acquisition errors give bounded infinite
cumulative regret. Moreover, for all $E\ge0$ and $0<\eta\le1$, whenever
$T\ge C_0(1+E/(\eta B))$,
\[
\begin{gathered}
E+cB\log(2+E/B)
 \le W_T(E,\eta)\\
\le E+CB\log(2+E/B).
\end{gathered}
\]
\end{theorem}

A total deficit of order \(B\) preserves the order of the exact
regret bound. For larger budgets, even a small cap \(\eta B\) on
individual deficits permits the worst-case excess over \(E\) to
grow logarithmically in \(E/B\) once the horizon is sufficiently
long. Exact maximization remains admissible for every \(E\).
\citet[Theorem~3]{kimgrid} analyze accumulated relative acquisition
errors for regularized GP-UCB through information gain. Here the
deficits are additive and measured against the exact interpolant.
Appendix~\ref{sec:acquisition} proves the theorem.

To see why the logarithm depends on the budget, write
\(\Delta_t=f^*-f(x_t)\) and, for positive losses, set
\(r_t=(\Delta_t-D_t)_+/\Delta_t\). On rounds with \(r_t\ge r>0\),
each cube receives \(O(1/r)\) assignments. The summation argument
of Theorem~\ref{thm:critical} then bounds the total loss on these
rounds by \(O(B/r)\) (Lemma~\ref{lem:residual}). Hence each dyadic
range \(r<r_t\le2r\) contributes \(O(B)\) to the sum of residual
losses \(r_t\Delta_t\). For \(r_t\le B/(2B+E)\), we have
\(r_t\Delta_t\le BD_t/(B+E)\), so all such rounds together
contribute \(O(B)\) when the total deficit is at most \(E\).
Only \(O(\log(2+E/B))\) dyadic ranges remain. For \(E\ge B\),
the lower-bound construction makes the interpolant exact after
one observation. Thereafter
\(\Delta_t-D_t=B\sigma_t(x_t)-(\max_Q U_t-f^*)\).
An initial run of exact maximization reduces \(\max_Q U_t-f^*\)
enough for the bonuses at suitably spaced queries to give a
harmonic lower bound on the total excess over their deficits.

With coefficient one on the cumulative deficit, no additive constant
independent of \(T\) suffices.
The two bounds in Theorem~\ref{thm:acquisition} also determine the
correction for a larger coefficient. Let \(A(\delta)\) be the supremum of
\(R_T-(1+\delta)\sum_{t\le T}D_t\) over finite horizons, objectives in
the ball and executions. For \(0<\delta\le1/2\),
\[
 c\log(2+\delta^{-1})-1
 \le A(\delta)/B
 \le \sup_{x\ge0}\{C\log(2+x)-\delta x\}.
\]
For the lower bound take \(E=B/\delta\), \(\eta=1\) and a horizon
long enough for the theorem to apply. For the upper bound use the
actual deficits as tolerances and set \(x=\sum_{t\le T}D_t/B\).
The supremum on the right is attained at \((C/\delta-2)_+\).
Thus \(A(\delta)\asymp B\log(1/\delta)\) as \(\delta\downarrow0\).

\paragraph{Grid resolution and score accuracy.}

Since the spectral density has a finite first absolute moment at
\(\nu=d\), the inequality \(1-\cos u\le 2|u|\) gives
\(\|k_x-k_y\|_{\HH}^2=2(k(x,x)-k(x,y))\le C_{d,k}|x-y|\).
Contractivity of the past projection and the reverse triangle
inequality for \(\sigma_t\) imply
\(|U_t(x)-U_t(y)|\le 2B\|k_x-k_y\|_{\HH}\) at every history.

Suppose \(x_t\) maximizes the computed score on a regular grid of
mesh \(h_t\) in each coordinate. Let \(z\) maximize \(U_t\) on \(Q\)
and let \(y\) be a nearest grid point to \(z\), so that
\(|z-y|\le\sqrt d\,h_t\). If every computed score is within
\(\tau_t\) of its exact value, the comparison of \(x_t\) with \(y\)
can lose at most \(2\tau_t\). Thus
\[
 D_t=\bigl[U_t(z)-U_t(y)\bigr]+\bigl[U_t(y)-U_t(x_t)\bigr]
 \le C_{d,k} B\sqrt{h_t}+2\tau_t .
\]
Taking \(h_t=2^{-\lceil4\log_2(t+1)\rceil}\) and
\(\tau_t=B/(t+1)^2\) makes \(D_t\le C_{d,k}B/(t+1)^2\).
Theorem~\ref{thm:acquisition} then gives cumulative regret
\(O_{d,k}(B)\) with \(O_d((t+1)^{4d})\) grid points at round \(t\).

When \(d\ge2\), the spectral density has a finite second moment.
Consequently \(\|k_x-k_y\|_{\HH}\le C_{d,k}|x-y|\), and
the discretization term is at most \(C_{d,k}Bh_t\). The coarser
mesh \(2^{-\lceil2\log_2(t+1)\rceil}\) gives the same deficit bound
with \(O_d((t+1)^{2d})\) grid points at the same score accuracy.
These counts leave open the cost of evaluating the kernel and
solving the interpolation system to that accuracy.

\paragraph{Errors in function evaluations.}
An error in a reported value can affect every subsequent interpolant.
Suppose an absolute error bound \(a_t\) is announced before query \(t\)
and the report \(y_t\) satisfies \(|y_t-f(x_t)|\le a_t\).
A separate interpolation policy attains
\(R_T\le C_{d,k}(B+\sum_{t\le T}\min\{B,a_t\})\) at every
horizon (Theorem~\ref{thm:accuracy}). For a uniform tolerance
\(a=a(T)\), the minimax regret is \(O(B)\) exactly when \(a=O(B/T)\).

The schedule \(a_t=B/t\) gives minimax regret of order \(B\log(1+T)\).
Reversing the same tolerances reduces the order to \(B\)
(Theorem~\ref{thm:schedules}). Indeed, in reverse order the first
\(\lceil T/2\rceil\) tolerances are at most \(2B/T\), so the interpolation
policy incurs total loss \(O(B)\) in these rounds. Some query has loss
\(O(B/T)\). Choosing the query with the largest report adds at most
\(4B/T\) to this gap. Repeating it costs only \(O(B)\) over all remaining
rounds.

Theorem~\ref{thm:bits} gives the bit complexity under the oracle of
Appendix~\ref{sec:dyadic}. With exact evaluations and known class
parameters, continuous interpolation attains the minimax rates for
the Sobolev balls of Section~\ref{sec:critical} (Theorem~\ref{thm:sobolev}).

\section{Conclusion}

At the critical Mat\'ern smoothness \(\nu=d\), noiseless GP-UCB with
the RKHS radius as its exploration multiplier incurs bounded cumulative
regret. The key constraint is that all query losses
come from the same nonnegative function. Local approximation of this
function allows us to sum the losses across scales without a logarithmic
factor. The bound persists under summable errors in maximizing the score.
The separation from expected improvement concerns what happens after
a maximizer has been found. On the affine example in dimension \(d\ge2\),
exact expected improvement continues to incur linear cumulative regret
even though its best observed value is already optimal.

\clearpage
\begingroup
\interlinepenalty=10000

\endgroup

\clearpage
\appendix

\section{Sharp stability under approximate acquisition maximization}
\label{sec:acquisition}
The fixed-size inverse estimate in Lemma~\ref{lem:criticalvisits}
uses a unit diagonal and uniformly bounded entries above it.
Under approximate maximization, the uncertainty bonus need only
cover a constant fraction of the gap left after subtracting the
acquisition error. Scaling the rows to keep the upper entries bounded
can therefore leave small diagonal entries. A lower bound on the fraction of each gap left after subtracting the acquisition error gives a lower bound on each diagonal entry. Since their product is the determinant of the triangular matrix, an upper bound on the determinant limits the number of visits. We obtain this upper bound
by approximating the rows simultaneously by piecewise polynomials
at several resolutions, each of which bounds a different part of
the singular value sequence.

The determinant bound below also follows from
\citet[Lem.~5.2, Eq.~(5.6)]{vp} applied to the Gram matrix
of the columns of \(A\). The common interpolation spaces in
our proof give the required local Kolmogorov widths.
We give a direct singular-value proof to track the dependence
on the entry bound and the cube volume.

\begin{lemma}[Multiscale determinant bound]\label{lem:multidet}
Let $v_1,\ldots,v_q$ be mutually orthogonal elements of $\HH$
of norms at most $L$, and let $y_1,\ldots,y_q$ belong to a dyadic
cube $C$ with $L|C|\le1$. If $A_{ij}=v_i(y_j)$ and
$|A_{ij}|\le H$, then
\[
 |\det A|\le (C_H/q)^q,
\]
where $C_H$ depends only on $H,d,k$.
\end{lemma}

\begin{proof}
Subdivide $C$ into $2^{ld}$ equal dyadic descendants. On each
descendant interpolate every $v_i$ at the same polynomial Fekete
nodes as in Lemma~\ref{lem:fekete}, using the full closed descendant
as the interpolation set. Assign boundary points consistently.
In the matrix $A_l$ of interpolated values, the columns in one
descendant lie in the span of its $K$ node columns. Thus
$\operatorname{rank}(A_l)\le K2^{ld}$.

For every Euclidean unit vector $b\in\R^q$, orthogonality gives
$\|\sum_i b_i v_i\|_{\HH}\le L$. By linearity of interpolation,
Lemmas~\ref{lem:fekete} and~\ref{lem:criticalapprox} give
\[
 |(b^\top(A-A_l))_j|
 \le (1+K)JL|C|2^{-ld}\le C_1 2^{-ld}.
\]
Taking the supremum over $b$ separately for each column yields
$\|A-A_l\|_{\mathrm F}\le C_1\sqrt q\,2^{-ld}$.
In particular, the column space of \(A_l\) approximates every column
to accuracy \(C_1 2^{-ld}\). Taking the largest \(l\) with
\(K2^{ld}\le r\) gives a width bound \(C/r\) for \(r\ge K\).
For \(r<K\) the bound \(H\sqrt q\) suffices. In the geometric mean
in \citet[Eq.~(5.6)]{vp}, only the first \(2K-1\) factors can use
this latter bound since the widths have indices \(\lfloor j/2\rfloor\).
The resulting bound on \(|\det A|^{1/q}\) is \(C_H/q\) by
\((q!)^{1/q}\ge q/e\).

Write $\lambda_1\ge\cdots\ge\lambda_q$ for the singular values
of $A$. For $j\ge2K$ take the largest $l\ge0$ with
$K2^{ld}\le j/2$. The span of the first $j$ right singular
vectors intersects $\ker A_l$ in dimension at least $j/2$.
On each unit vector in this intersection the norm of $A-A_l$
applied to the vector is at least $\lambda_j$. Summing over an
orthonormal basis of the intersection gives
\[
 \lambda_j\le (2/j)^{1/2}\|A-A_l\|_{\mathrm F}
 \le C_2\sqrt q\,j^{-3/2}.
\]
Here maximality of $l$ gives $2^{-ld}<2^{d+1}K/j$.
For the remaining indices use $\lambda_j\le\|A\|_{\mathrm F}\le Hq$.
Only $2K-1$ factors can require this coarser bound.
Consequently, increasing constants to cover $q<2K$,
\[
 |\det A|\le C_3^q q^{2K}q^{q/2}(q!)^{-3/2}
 \le (C_H/q)^q,
\]
using $q!\ge(q/e)^q$ and boundedness of $q^{2K/q}$.
\end{proof}

\begin{lemma}[Visits with a positive residual gap]\label{lem:residual}
Put $\Delta_t=f^*-f(x_t)$ and
$p_t=(\Delta_t-D_t)_+$. For every $0<r\le1$,
\[
 \sum_{\substack{t\le T:\ \Delta_t>0\\p_t\ge r\Delta_t}}
       \Delta_t\le CB/r .
\]
\end{lemma}

\begin{proof}
Use the orthonormal directions, widths $s_t$, energies and
partition into at most seven blocks from the proof of
Lemma~\ref{lem:criticalvisits}. Their construction and
\eqref{eq:blockresidual} require no maximizing assumption.

Fix an ordinary block and selected indices satisfying the condition
in the sum, with gaps in $(a,2a]$. Since $\max_Q U_i\ge f^*$,
$p_i\le (U_i(x_i)-f(x_i))_+$. A zero-width or repeated query
cannot contribute to the sum. Optimism gives
$p_i\le 3Bs_i/2$ by \eqref{eq:blockresidual}. For two such
indices $i\le j$ the approximate maximizing inequality gives
\[
 f(x_j)+B\sigma_i(x_j)/2
 \le f(x_i)+3Bs_i/2+D_i .
\]
Since $D_i\le\Delta_i$, we have
$f(x_i)-f(x_j)+D_i=\Delta_j-\Delta_i+D_i\le2a$.
Thus $\sigma_i(x_j)\le3s_i+4a/B$.

Consider $q$ such indices in chronological order in a cube $C$
with $B|C|\le a$. Normalize their directions by
$w_i=\max(s_i,a/B)$, taking $v_i=u_i/w_i$.
The evaluation matrix $A_{ij}=v_i(x_j)$ is upper triangular by
orthogonality to past kernel sections. For $i\le j$,
\[
 |A_{ij}|\le \frac{\sigma_i(x_j)}{w_i}
 \le\frac{3s_i+4a/B}{\max(s_i,a/B)}\le7,\qquad
 A_{ii}=\frac{s_i}{w_i}\ge\frac{2r}{3},
\]
where $s_i\ge2p_i/(3B)>2ra/(3B)$ and $r\le1$. Its rows come from orthogonal functions of
norm at most $B/a$. Lemma~\ref{lem:multidet} applied with $L=B/a$ now gives
\[
 (2r/3)^q\le(C_7/q)^q,\qquad q\le 3C_7/(2r).
\]
Singleton blocks obey the same count after increasing the constant.

Use the gap intervals $a_\ell=M_0B2^{-\ell}$ from
Lemma~\ref{lem:criticalvisits}, assigning their queries to depth
$\lceil\ell/d\rceil$. Then $B|C|\le a_\ell$ and
$\Delta_t\le M_0 2^d B|C|$. Each depth represents at most $d$
intervals. The multiplicity is thus at most $\lceil C_4/r\rceil$.
Apply Lemma~\ref{lem:charging} to this subsequence with the
full-tree error bound of Lemma~\ref{lem:criticalapprox}.
The explicit linear dependence on multiplicity in
\eqref{eq:charging-bound} proves the claim.
\end{proof}

\begin{proof}[Upper bound in Theorem~\ref{thm:acquisition}]
Write $E'=\sum_{t\le T}D_t$ and take
$J'=\lceil\log_2(2+E'/B)\rceil$.
Within each dyadic range, the residual fraction offsets the reciprocal dependence on that fraction in the preceding lemma. The cutoff leaves a tail that we can bound using the acquisition budget. For each $0\le j<J'$, the indices with
$2^{-j-1}<p_t/\Delta_t\le2^{-j}$ contribute at most
\[
 2^{-j}\sum_{p_t\ge2^{-j-1}\Delta_t}\Delta_t\le 2CB
\]
to $\sum_t p_t$, by Lemma~\ref{lem:residual}, omitting zero
gaps throughout.
On the remaining indices,
$p_t\le2^{-J'}\Delta_t$ implies
$p_t\le2^{1-J'}D_t$. Their total contribution is at most $2B$.
Now $\Delta_t\le D_t+p_t$ and $E'\le E_T$ give the result.
\end{proof}

\begin{proof}[Lower bound in Theorem~\ref{thm:acquisition}]
We record a consequence of the determinant lemma. Along any
sequence, the number of widths $s_t>z$ is at most $C_5/z$.
Indeed, for any finite subsequence of such indices apply
Lemma~\ref{lem:multidet}
on $Q$ with $v_i=u_i$, $L=1$ and $H=\kappa$. The triangular
determinant exceeds $z^q$, proving the count.

Set
\[
 F=-\frac{Bk_0}{4\kappa\max(1,\kappa)}.
\]
Since $\|k_0\|_{\HH}=\kappa$, we have
$\|F\|_{\HH}\le B/4$ and $\|F\|_\infty\le B/4$.
Thus $F$ belongs to the ball and has gaps at most $B/2$.
Its gap at the origin is $aB$ for some fixed $a>0$, by strict
spectral positivity. Fix a closed interior cube $P$ on which
its gap is at least $aB/2$, using continuity near the origin.

Write $n=\max(1,\lceil E/(\eta B)\rceil)$.
First suppose $E\ge B$ and take $f=\rho F$ with
$\rho=E/(nB)\le\eta$. Query the origin first, an exact maximizing
choice by stationarity. Thereafter $m_{t-1}=f$ because the past
span contains $k_0$. Thus
\[
 M_t=\max_Q U_t-f^*\ge0
\]
is nonincreasing from the second round onward, and
\[
 \Delta_t-D_t=Bs_t-M_t .
\]
Over the next $n$ queries the widths can contribute a harmonic sum
to the excess of regret over deficits, provided the sum of the
$M_t$ terms stays small. Since $M_t$ is nonincreasing, first
continue exact maximizing choices until $M_t\le\lambda B/n$,
where $\lambda>0$ is a small fixed constant chosen below.
This limits the subtraction over the subsequent $n$ queries to
$\lambda B$ without spending any acquisition budget on the initial stage.
Every intervening choice has $s_t>\lambda/n$, so this initial
stage takes at most $1+C_5n/\lambda$ queries.
By Theorem~\ref{thm:critical}, at most $C_6/\rho$ of its queries
belong to $P$, independently of $\lambda$, since each costs at least $a\rho B/2$.
Extend this exact prefix by exact choices to apply that theorem.

Next make $n$ queries in the concentric half-sized cube of $P$.
At the $j$th such query one can select a point whose distance
from all earlier queries is at least
\[
 h_j=c_1(j+\rho^{-1})^{-1/d}.
\]
Indeed, previous queries in $P$ exclude at most
$(C_6/\rho+j)$ balls of radius $h_j$, whose total volume is
smaller than the half-sized cube for sufficiently small $c_1$.
Points outside $P$ are separated by the fixed interior margin.
Decrease $c_1$ also to keep the new ball inside $P$.
The smooth bump construction of Appendix~\ref{sec:lower}, with
$\psi(0)=1$, centered at this point with radius $h_j$ and unit native norm bound,
vanishes at all earlier queries. Its value at the center is at least $c h_j^d$, since $\nu=d$.
The reproducing property on the orthogonal complement of the
previous kernel sections gives $s_t\ge c_2/(j+\rho^{-1})$.

Each of these acquisition deficits is at most
$\rho B/2+\lambda B/n\le\rho B$ for $\lambda\le1/2$.
Their sum is at most $E$, while their total excess of regret
over deficits is at least
\[
 c_2 B\sum_{j=1}^n(j+\rho^{-1})^{-1}-\lambda B
 \ge c_3B\log(1+E/B)-\lambda B .
\]
Indeed, since $E/B=n\rho\ge1$, integral comparison gives
\[
 \sum_{j=1}^n(j+\rho^{-1})^{-1}
 \ge \log\Bigl(1+\frac{E}{B(1+\rho)}\Bigr)\ge\tfrac12\log(1+E/B).
\]

Spend the remaining budget by repeating the origin whenever its
current deficit fits. That deficit is $a\rho B+M_t$, between
$a\rho B$ and $\rho B$. At most $n/a$ repetitions are needed.
Spend any positive remainder in one query by continuity of the
deficit on the connected cube, between an acquisition maximizer
and the origin. Each additional query contributes at least
$-\lambda B/n$ to regret minus deficit. The total acquisition deficit is now exactly $E$. The excess is at least
\[
 B\left[\tfrac12c_2\log(1+E/B)-(2+1/a)\lambda\right].
\]
Choosing $\lambda\le c_2\log(2)/(4(2+1/a))$ makes this at least
$(c_2/8)B\log(2+E/B)$ for $E\ge B$.

For $E<B$ use $f=F$ and the same initial exact stage. Its first
query costs $aB$. Subsequently spend the budget in increments
of $\min(a,\eta)B$ and a possible smaller final increment.
Each is attainable by the same continuity argument since the
origin has deficit at least $aB$. There are at most $n/a+1$
such queries. Their total excess is at least
$-(1/a+1)\lambda B$, leaving at least $aB/2$ excess after a
further fixed decrease of $\lambda$ to ensure
$(1/a+1)\lambda\le a/2$. This covers $E=0$ and gives the required
bound since $\log(2+E/B)\le\log3$ in this case.

Both constructions take at most $C_0 n$ rounds after enlarging
the fixed constant. Fill any unused rounds by exact maximizing
choices, which incur nonnegative regret and zero deficit.
This completes the proof.
\end{proof}

\section{Inexact observations and finite precision}\label{sec:dyadic}

Fix the restricted Mat\'ern kernel at $\nu=d$. Before $x_t$ is chosen, the environment announces an absolute error bound $a_t\ge0$. It may choose the bound from the past. After seeing $x_t$, it may return any $y_t$ satisfying $|y_t-f(x_t)|\le a_t$. Only the report is observed. The loss in \eqref{eq:loss} uses the true value at every query, including a repeated query. A constant envelope $a_t=a$ allows any error between $-a$ and $a$, including zero. Write $V_T(B,a)$ for the infimum, over policies allowed to know $T$ and $a$, of the supremum over fixed objectives in the native ball and admissible response rules of the expected loss. The expectation is over the policy's independent random seed. Deterministic response rules suffice for the lower bound.

\begin{theorem}[Accuracy at every prefix]\label{thm:accuracy}
For each fixed $d,k$ as above and $B>0$, one deterministic anytime policy on dyadic points satisfies, for every fixed $f$ of native norm at most $B$, every sequence of announcements and admissible replies, and every integer $T\ge1$,
\begin{equation}\label{eq:accuracy}
 R_T\le C\left(B+\sum_{t=1}^T\min\{B,a_t\}\right).
\end{equation}
For a uniform envelope, every $T\ge1$ and every $a\ge0$ satisfy
\begin{equation}\label{eq:floor}
 c\{B+T\min(B,a)\}\le V_T(B,a)\le C\{B+T\min(B,a)\}.
\end{equation}
The constants depend only on the fixed dimension and kernel.
\end{theorem}

Equation~\eqref{eq:floor} gives the accuracy needed before a prescribed horizon. A common tolerance $a\le c_0 B/T$ gives order-$B$ worst-case regret. Conversely, along growing horizons an order-$B$ guarantee with a common tolerance $a=a(T)$ requires $a(T)=O(B/T)$. For varying envelopes, \eqref{eq:accuracy} gives a sufficient condition. In particular a finite sum of clipped envelopes bounds the loss over the entire run.

The policy restricts interpolation to candidate maximizers because even a cube containing a maximizer can have nodes whose loss exceeds the required bound. On the unit square at critical smoothness, \(f(u,v)=-\lambda v\), with \(\lambda>0\) scaled to fit the norm bound, attains its maximum along the entire bottom edge. A query on the upper edge of an adjacent square of side \(h\) incurs loss \(\lambda h\), which decreases linearly with \(h\) while the required bound is proportional to \(Bh^2\). When the candidate set lies on a line, interpolation needs at most as many nodes as the dimension of the polynomial space restricted to that line.

In continuous-fidelity optimization the learner may choose a level
of approximation under a cost constraint \citep{boca}. \citet[Thm.~1]{sen} use a tree of spatial regions to control the error
of a final recommendation, and \citet{multi} require a certificate of its accuracy for Lipschitz
objectives. Here each trial contributes its true gap and the environment
chooses the tolerance before the trial. This differs also from a total
corruption budget in the presence of random noise \citep{corrupt} and
from a uniform error in the objective model \citep{misspec}.

To specify a bit cost, measure all values in units of a known radius $b$, with $B\le b\le2B$. One can take $b=B$ in normalized units or supply a dyadic upper radius. The fixed kernel and rational upper bounds on its evaluation, approximation and continuity constants are part of the model. At depth $l$ the policy uses the scale $v_l=2^{-ld}$. Before the point is chosen it can read the bit $\mathbf{1}\{a_t\le b v_l\}$. The policy admits a measurement only if the envelope in \eqref{eq:accuracy} passes this test. On waiting rounds it still makes a query but ignores the reply. On an admitted measurement the oracle provides a bounded dyadic approximation to $y_t/b$ on the $v_l$ mesh with absolute error at most $v_l$. For the upper bound it also suffices to give a mesh value within $2v_l$ of $f(x_t)/b$ on those rounds. This allowance includes the rounding of the reply. Waiting rounds require no reply bits.

\begin{theorem}[Bit complexity]\label{thm:bits}
At fixed $d$ and kernel, the policy of Theorem~\ref{thm:accuracy} admits an implementation with polynomially many bit operations through $T$ in normalized units under the preceding oracle. Coordinates and admitted replies at round $t$ use $O_{d,k}(\log(t+1))$ bits each. With selectable accuracy one may request absolute error $b v_l$ on processing rounds and obtain $R_T\le C B$ for every $T$.
\end{theorem}

The polynomial-time statement concerns the interpolation policy.
It assumes that the oracle compares the announced tolerance with the
requested accuracy before the query. The bit count covers the normalized
protocol, with details in Appendix~\ref{sec:complexity}.
The rule \eqref{eq:ucb} assumes exact values and exact maximization.

At each level the policy selects interpolation nodes from a finite
set of eligible points. The announced tolerances determine when these
nodes can be measured.

Set $F=f/b$ and $F^*=\max_Q F$. In normalized units Lemma~\ref{lem:approx} and native-norm equivalence give $e_C(F)\le J_0 v_l$ and $\sum_{C\in\mathcal D_l} e_C(F)\le J_0 2^{-ld/2}$. Also $|F(x)-F(y)|\le H\|x-y\|_\infty^{1/2}$ by Sobolev embedding, since $3d/2>d/2+1/2$. Fix rational upper bounds $J_0,H$ and a bound on $\|F\|_\infty$. These constants cover the entire normalized ball.

Use a grid $D_l$ on $Q$ of mesh $v_l^2=2^{-2dl}$, including both endpoints on each axis. Write $q_l(x)$ for coordinatewise rounding down on this grid, with $q_l(1)=1$ in each coordinate. Then $q_l q_{l+1}=q_l$ and $|F(x)-F(q_l x)|\le H v_l$. Partition the grid by the dyadic boxes of side $2^{-l}$, assigning internal faces to the box on their right in each coordinate and including the outer endpoint. Approximation estimates use their closures.

All root vertices are eligible. At a later level a grid point $y$ is eligible precisely when $q_{l-1}(y)$ was retained. For each box let $S$ be its finite set of eligible points. Skip the box if $S=\varnothing$. In a fixed monomial order, keep each column of its evaluation matrix that increases the rank. The resulting $r$ columns span $\mathcal P_m|_S$ and $1\le r\le K$. Pick $r$ nodes whose absolute evaluation determinant is at least half the maximum for these columns. One implementation enumerates all tuples and takes the first maximizer. The maximum is positive. Cramer's rule gives an absolute bound of two for every cardinal weight on $S$, including when $r<K$. A replacement row that repeats another row gives a zero numerator.

Process the boxes and their nodes in fixed order. Store one admitted value per node. On each eligible point, interpolate the stored values in the restricted basis and compute a rational score $s_l(x)$ within $v_l$ of that interpolant. All subsequent comparisons use the stored scores. On a processing round the stored normalized value differs from $f(x_t)/b$ by at most $2v_l$. This follows directly under the combined tolerance, or by adding the measurement and representation errors of at most $v_l$ each. Polynomial reproduction and the operator norm bound $2K$ therefore give
\begin{equation}\label{eq:score}
 |s_l(x)-F(x)|\le D v_l,\qquad D=(1+2K)J_0+4K+1 .
\end{equation}
With exact real reports one can round once to this precision by bounded bisection with comparisons. The node design uses only the eligible points. Computing scores from the stored reports requires no further objective evaluations.

After all boxes at level $l$ have been processed, select an incumbent $z_l$ whose stored score $s_l(z_l)$ is within $v_l$ of the largest score. The implementation takes the first maximizer. Retain the points with score at least $s_l(z_l)-(2D+H)v_l$. Future comparisons refer to these discrete points even when the continuous region between them has low values.

\begin{lemma}\label{lem:gridgap}
For every maximizer $x^*$, $q_l(x^*)$ survives each completed level. Every retained point has gap $F^*-F(x)\le(4D+2H+1)v_l$. At each depth $l$, every processing query in a box $C$ has gap at most $A|C|$ in normalized units, for a constant $A$ depending only on the fixed model.
\end{lemma}
\begin{proof}
At the root the projection is eligible. At subsequent levels eligibility follows from the preceding retention and the composition law for $q_l$. Its score is at least $F^*-(H+D)v_l$ by \eqref{eq:score}, and every score is at most $F^*+Dv_l$. Thus the projection meets the threshold. The incumbent has score at least $F^*-(H+D+1)v_l$. Subtract the retention margin and then the score error to get the retained-point bound. Every eligible child lies within $v_l^2$ of a retained parent, so its gap is at most $(4D+3H+1)v_l$. Its box has volume $2^{-d}v_l$. At the root the evaluation bound suffices. These estimates hold before the child level has been fully processed.
\end{proof}

\subsection{When to use a report}
At time $t$, let $l$ be the next unfinished level. We delay construction
of the grid until its $(2^{2dl}+1)^d$ points can be enumerated in
polynomial time in $t$. The delay must also keep the total loss from
waiting summable over levels. Since the incumbent costs $O(b v_l)$
per query for $l\ge1$, a delay of at most $2^{ld/2}$ rounds at level
$l$ costs $O(b2^{-ld/2})$. While $t<2^{\lfloor ld/2\rfloor}$, query
$z_{l-1}$ and discard the feedback. Use the origin at the root until there is an incumbent. Once the time test passes, read the accuracy bit. If $a_t>b v_l$, take the same waiting action. Otherwise initialize the current grid if needed and query the next processing node. On finishing the level compute the scores and retention immediately, deferring construction of the child grid until its first admitted round. A waiting round in the middle of a level leaves its table intact. The incumbent belongs to the last completed grid and can be queried even if it was never an interpolation node.

For the upper bound in Theorem~\ref{thm:accuracy}, we bound the regret of processing and waiting queries separately.
\begin{proof}
Fix any prefix and call a box active for this prefix when it contains at least one processing query assigned to it. Lemma~\ref{lem:gridgap} applies even to an unfinished level. Each active box has at most $K$ interpolation nodes, each measured at most once, and every processing query there has normalized gap at most $A|C|$. Apply Lemma~\ref{lem:charging} with $g=F^*-F$, budget parameter $B=1$, $N=K$ and $E=J_0/(1-2^{-d/2})$. The full-tree error bound follows by summing the levelwise estimate at the start of this section, and Lemma~\ref{lem:gridgap} supplies the assignment gap bound. Each positive-gap processing query is assigned to its processing box, while zero-gap queries may be omitted. No waiting point enters this assignment. Thus all processing queries in the prefix cost $O(b)$, even for an incomplete level.

Every waiting query at level $l$ costs $O(b v_l)$ by the preceding incumbent bound and $v_{l-1}=2^d v_l$, with the root covered by bounded evaluation. At most $2^{ld/2}$ waits per depth can fail the time test. Their costs sum to $O(b)\sum_{l\ge0}2^{-ld/2}=O(b)$. For every remaining wait $b v_l<a_t$ and $v_l\le1$, so its loss is $O(\min(b,a_t))$. As $B\le b\le2B$, summing proves \eqref{eq:accuracy}. Each completed level used at least one measurement. The three kinds of rounds exhaust even a prefix of a run that waits forever.
\end{proof}

The lower bound in Theorem~\ref{thm:accuracy} follows from a pair of affine objectives that admit identical reports.
\begin{proof}
Choose a fixed nonconstant affine $u$ with $\|u\|_\infty\le1$. It has finite positive restricted native norm $M$ because it has a smooth compactly supported extension equal to $u$ on $Q$. Set $r=\min(a,B/M)$. With common announcement $a$, both $ru$ and $-ru$ admit the all-zero report after every action. Couple any policy's random seed between the two runs. Its actions agree pathwise, and at each action the two gaps sum to $r(\max u-\min u)$. One fixed sign therefore has expected loss at least $Tr(\max u-\min u)/2$. Separately, the same sign argument with amplitude $B/M$ applies to the first query before either world returns a report. Subsequent replies may be exact. The harder sign can differ between the two arguments. The maximum of their bounds is at least half their sum, proving \eqref{eq:floor} together with \eqref{eq:accuracy}.
\end{proof}

The zero transcript also occurs under uniform nearest rounding when the bin about zero has half-width at least $c a$ for a fixed $c>0$. Taking amplitude $\min(B/M,ca/2)$ gives the same order and avoids ties. For a prescribed sequence $(a_t)$ the same construction at amplitude $\min(B/M,\min_{t\le s}a_t)$ over the first $s$ rounds gives a lower bound of order $\max_{1\le s\le T}s\min(B,\min_{t\le s}a_t)$ in addition to the first-query bound. After $s$ the replies can be exact. This argument identifies the sharp rate for a uniform envelope. For general nonuniform sequences the two bounds leave the minimax dependence undetermined.

Appendix~\ref{sec:complexity} proves the bit complexity bound
and explains the precision needed for the announcements themselves.

\subsection{The order of prescribed tolerances}\label{sec:schedules}

A fixed collection of error bounds can lead to different minimax losses depending on when accurate reports become available. Write \(V_T(B;\mathbf a)\) for the value in the inexact model when the entire nonnegative sequence \(\mathbf a=(a_1,\ldots,a_T)\) is given to the policy in advance. Put
\[
 S_T=\sum_{t=1}^T \min\{B,a_1,\ldots,a_t\},\qquad
 J=\max\bigl(\{0\}\cup
 \{1\le j\le T:\#\{t:a_t\le B/j\}\ge j\}\bigr).
\]
The running minimum in \(S_T\) determines how much of a sequence of nested peaks can remain hidden through each trial. The count \(J\) depends only on the multiset of tolerances and limits how many trials can distinguish a localized bump from zero in the second lower bound.

\begin{theorem}\label{thm:schedules}
At critical smoothness \(\nu=d\), for every fixed kernel, \(T\ge1\), \(B>0\) and prescribed schedule,
\[
 c\left(S_T+\frac{BT}{J+1}\right)
 \le V_T(B;\mathbf a)
 \le C\left(B+\sum_{t=1}^T\min\{B,a_t\}\right).
\]
If the tolerances are nonincreasing up to some index and nondecreasing thereafter, then
\[
 V_T(B;\mathbf a)\asymp S_T+\frac{BT}{J+1}.
\]
Among all permutations the minimum value has order \(BT/(J+1)\) and the maximum has order \(B+\sum_{t=1}^T\min\{B,a_t\}\). The nondecreasing and nonincreasing orders, respectively, attain these rates. All constants depend only on the dimension and kernel.
\end{theorem}

\begin{proof}
The general upper bound follows from Theorem~\ref{thm:accuracy}. For the first lower bound we use a single random objective that hides a sequence of independent spatial choices. Fix a smooth function on the unit cube supported in its interior, taking values in \([0,1]\) and equal to one on the central cube of side \(1/2\). For an axis-parallel cube \(C\) of side \(r\le1\), denote its translated and rescaled copy by \(\phi_C\). The Fourier estimate in Appendix~\ref{sec:lower} gives \(\|\phi_C\|_{\HH}\le C_k r^{-d}\).

Starting from \(Q\), place two disjoint closed subcubes of relative side \(1/8\) inside the central half of every cube. At each depth choose one of the two children by an independent fair bit, obtaining nested cubes \(C_1,C_2,\ldots\). With \(L=8^{2d}\), let
\[
 f=\sum_{j\ge1} h_j\phi_{C_j},\qquad h_j=\eta B L^{1-j}.
\]
The sum of the native norms is at most \(C_k\eta B\sum_{j\ge1} L^{1-j}8^{jd}\), so a fixed sufficiently small \(\eta>0\) places every objective in the ball. At the common point of the cubes all bumps attain their maximum. In particular the loss at any point is the sum of nonnegative losses from the individual levels.

Write \(H_j=\sum_{i\ge j}h_i\), with \(\eta\) small enough that \(H_1\le B\). For \(a_t>0\), take the least \(j_t\ge1\) with \(H_{j_t}\le a_t\), and report only the sum of the terms with \(i<j_t\) at the query. For \(a_t=0\) give the exact value. These are admissible responses. When \(b_t=\min\{B,a_1,\ldots,a_t\}>0\), let \(j\) be the least index with \(H_j\le b_t\). Every report before trial \(t\) depends only on the first \(j-1\) bits and the queries. Conditional on these bits and the policy seed, \(x_t\) misses the chosen child at depth \(j\) with probability at least \(1/2\). Its expected loss is at least \(h_j/2\ge c b_t\), by geometric spacing and \(h_1=\eta B\). Terms with \(b_t=0\) need no bound. Summation and averaging over the chosen objectives prove the \(S_T\) lower bound, including against randomized policies.

For the other lower bound, divide the cube into \(M=m^d\) boxes with \(m=\lceil(2J+2)^{1/d}\rceil\). Place a single bump \(H\phi_C\) in one box, where \(H=c_0B/M\) and \(c_0\le1\) is a fixed small constant. Each possible objective has norm at most \(B\). Report zero when \(a_t\ge H\), and the exact value otherwise. At most \(J\) trials have \(a_t<H\), by maximality of \(J\) if \(J<T\), and trivially if \(J=T\). Fix the policy seed and follow its all-zero trajectory. Exclude the boxes whose bumps are touched on these accurate trials. All remaining choices give that same trajectory. At any trial, at most one more bump is touched. Thus the average loss for a uniformly chosen box is at least \(H(M-J-1)/M\ge H/2\) at each trial. Averaging over the seed gives the second lower bound since \(M\le C_d(J+1)\). The larger of the two lower bounds controls their sum up to a factor of two.

For the matching upper bound, suppose the schedule first decreases weakly and then increases weakly. If \(J=0\), bounded evaluation suffices. Otherwise the sublevel set at \(B/J\) is an interval of at least \(J\) trials. Choose a consecutive block of \(J\) such trials containing a minimizer, with all earlier trials on the nonincreasing part. Use Theorem~\ref{thm:accuracy} up to the block, incurring at most \(C(B+S_T)\). Restart that policy for the block. Its total block regret is at most \(2CB\). The query with largest reported value in the block has true gap at most \(2CB/J+2B/J\), by comparison with the best query in the block. Repeat it for the remaining trials. This proves the asserted upper bound since \(BT/(J+1)\ge B/2\).

For a nondecreasing ordering, \(S_T\le BT/J\) when \(J>0\), and \(S_T\le BT\) always. For a nonincreasing ordering, \(S_T=\sum_t\min\{B,a_t\}\). The claims about permutations follow from the two general bounds.
\end{proof}

The two monotone rates also hold without knowing the future schedule or the horizon. For decreasing tolerances the policy of Theorem~\ref{thm:accuracy} suffices. For increasing tolerances, use it until the first \(t\) with \(a_t>B/t\), then repeat the point with largest previous report, or a fixed point if \(t=1\). At every horizon the initial block has length \(J\), so the same block argument applies. In particular, the tolerances \(B/t\) give regret of order \(B\log(1+T)\) in their original order and of order \(B\) when reversed.

\section{Lower bounds with exact evaluations}\label{sec:lower}
The loss of the best point found so far and the sum of the losses
incurred while finding it can have different rates. \citet[Thm.~5.3]{xucomplexity} bound the number of exact evaluations
needed by deterministic algorithms for a given simple regret. \citet[Thm.~4.4 and Rem.~4.5 in the preprint]{kimrandom} bound expected simple regret under
additional random exploration. For cumulative regret, \citet[Thm.~6]{li} give a related bump lower bound for noiseless cascades
with \(\nu\ge1\) and sufficiently large norm radius. With Gaussian
observation noise, the lower bounds of \citet[Thm.~2]{scarlettnoise} grow with the horizon even at critical
smoothness. Here the difficulty with exact reports is that a hidden peak
can go entirely unobserved.

\begin{proof}[Optimality of Theorem~\ref{thm:critical} and lower bounds in Theorems~\ref{thm:sobolev} and~\ref{thm:main}]

A first-query argument supplies $\Omega(B)$ in every dimension. Use the pair of objectives $F=Bk_0/\sqrt{k(0,0)}$ and $-F$. Their expected losses at the first trial sum to $\max F-\min F$, bounded below by a positive constant times $B$. Indeed, the positive spectral density gives $k(0,0)>k(0,e_1)$, where $e_1$ is the first coordinate vector. The first query has the same law under both objectives.

On a Sobolev ball, take any nonconstant smooth function \(u\)
rescaled to norm \(B\). The same comparison of \(u\) and \(-u\) gives
an average first-trial loss of \((\max u-\min u)/2\).

For the growing lower bound, take $m=\lceil(2T)^{1/d}\rceil$ and divide the cube into $m^d$ congruent subcubes. Write $z_j$ for the centers and $h=1/(3m)$. Fix a nonnegative smooth bump $\psi$ supported in the open Euclidean unit ball with maximum $\psi(0)=1$. For a small constant $b>0$, set
\[
 f_j(x)=bBh^\nu\psi((x-z_j)/h).
\]
These functions have disjoint supports and each has RKHS norm at most $B$. For completeness, the squared full-space Mat\'ern norm of this bump is bounded by a kernel-dependent constant times
\[
 b^2 B^2 h^{2\nu+d}\int_{\R^d}
       |\widehat\psi(v)|^2 (a^2+|v|^2/h^2)^{\nu+d/2}\,dv
 \le C b^2 B^2 .
\]
Here the full-space norm is the Fourier integral of the squared transform divided by $S$ (equivalently, the spectral feature representation), the Fourier transform of a smooth compactly supported bump decays faster than any power, and restriction cannot increase the norm.

For \(\mathcal F_{s,p}(B)\), use the same bumps with
\(\nu=s-d/p\). Their order-\(s\) seminorm on \(\R^d\) scales as
\(bBh^{\nu+d/p-s}=bB\). At fractional order this follows by changing
both integration variables in the double integral. Lower-order terms
are bounded by a constant times \(bB\) since \(h\le1\). Choosing \(b\)
sufficiently small thus places them in the Sobolev ball as well.

Condition on the policy's randomness and run it for $T$ steps with the zero objective. At most $T$ of the supports intersect this trajectory. For a uniform random $j$, with probability at least $1-T/m^d\ge1/2$ the trajectory misses the support of $f_j$. Under that event the same trajectory occurs with $f_j$, so every query loses $bBh^\nu$. Averaging over the randomization and the bump index gives a worst-case expected loss of at least $bBTh^\nu/2\ge c_kBT^{1-\nu/d}$. Combining the two bounds completes the proof.
\end{proof}

\section{Length-scale dependence at critical smoothness}

The coefficient in Theorem~\ref{thm:critical} depends on the length scale through both the oscillation of the objective and its local polynomial approximation errors. To quantify this dependence, fix \(\nu=d\), put \(s=3d/2\), and write \(a=1/\ell\) for the inverse length scale. Use the Fourier convention
\[
 k(x,y)=\int_{\R^d}e^{i\omega\cdot(x-y)}S_a(\omega)\,d\omega,
 \qquad
 S_a(\omega)=\frac{\kappa^2 a^{2d}}{Z_d}(a^2+|\omega|^2)^{-s},
\]
where \(Z_d=\int_{\R^d}(1+|\xi|^2)^{-s}\,d\xi\). Substitution of \(\omega=a\xi\) gives \(k(x,x)=\kappa^2\) for every \(a>0\).

\begin{theorem}[Regret at a prescribed length scale]\label{thm:extension}
On \(Q=[0,1]^d\), let \(V_T\) be the minimax expected regret with exact evaluations over the restricted RKHS ball \(\norm f_{\HH}\le B\), with expectation over the policy's random seed independent of \(f\). Let \(U_T\) be the supremum of \(R_T\) over the same ball and all executions of \eqref{eq:ucb}. For every \(d\ge1\) there are constants \(c_d,C_d>0\) such that for all \(a,\kappa,B>0\) and integers \(T\ge1\),
\[
 c_d B\kappa F_d(a,T)\le V_T\le U_T\le C_d B\kappa F_d(a,T),
\]
where
\[
 F_d(a,T)=
 \begin{cases}
 \min\{T,a^d\},& a\ge1,\\
 a,&0<a<1,\quad d\ge2,\\
 a\sqrt{\log(e/a)},&0<a<1,\quad d=1.
 \end{cases}
\]
The upper bound holds pathwise for arbitrary choices among maximizers. The least admissible coefficient in Theorem~\ref{thm:critical} has order \(\kappa\sup_{T\ge1}F_d(a,T)\), with constants depending only on \(d\).
\end{theorem}

\begin{proof}
Put \(H=\sup_{T\ge1}F_d(a,T)\) and \(D=\sup_{x,y\in Q}\norm{k_x-k_y}_{\HH}\). Every gap is at most \(BD\) by the reproducing property, and \(D\le2\kappa\). For long length scales we use the identity
\[
 \norm{k_x-k_y}_{\HH}^2
 =\frac{2\kappa^2}{Z_d}\int_{\R^d}
 \frac{1-\cos(a\xi\cdot(x-y))}{(1+|\xi|^2)^s}\,d\xi .
\]
Suppose \(a\le1\). For \(d\ge2\), the radial integrand of the second moment of the weight is bounded by \(r^{1-2d}\) for \(r\ge1\). Thus \(1-\cos t\le t^2/2\) and \(|x-y|\le\sqrt d\) give \(D\le C_d\kappa a\). For \(d=1\), using \(1-\cos t\le\min\{t^2/2,2\}\) gives
\[
 D^2\le C\kappa^2\left(a^2+a^2\int_1^{1/a}\frac{dr}{r}
                    +\int_{1/a}^\infty r^{-3}\,dr\right)
 \le C\kappa^2a^2\log(e/a).
\]
These orders are attained by the pair \(0,e_1\), where \(e_1\) is the first coordinate vector. On \(|\xi|\le1\) we have \(1-\cos(a\xi_1)\ge c a^2\xi_1^2\), giving a contribution of at least \(c_d\kappa^2a^2\) to the squared distance. In dimension one the same inequality on \(1\le\xi\le1/a\) contributes at least \(c\kappa^2a^2\int_1^{1/a}d\xi/\xi\). In particular \(D\le C_d\kappa H\) for all \(a\), and \(\norm{k_{e_1}-k_0}_{\HH}\ge c_d\kappa H\) for \(a\le1\).

For \(u\in\HH\), take its minimum-norm full-space extension \(v\) as in Appendix~\ref{sec:localproof}. The full-space squared norm has Fourier weight \(1/S_a\), up to a factor depending only on the Fourier convention and \(d\). Hence
\[
 \begin{aligned}
 \int_{\R^d}|\omega|^{2s}|\widehat v(\omega)|^2\,d\omega
 &\le \int_{\R^d}(a^2+|\omega|^2)^s|\widehat v(\omega)|^2\,d\omega\\
 &\le C_d\kappa^2a^{2d}\norm u_{\HH}^2 .
 \end{aligned}
\]
At each depth \(n\), the sum of \(E_C(u)^2\) over \(C\in\mathcal D_n\) is bounded by the squared full-space order-\(s\) seminorm of \(v\). For integer \(s\) this follows by disjointness of the cube interiors, and Plancherel bounds the full-space sum by \(C_d\int |\omega|^{2s}|\widehat v|^2\). For \(s=m+\theta\) with \(0<\theta<1\), the local integrals use only pairs in the same cube. The full-space difference identity in Appendix~\ref{sec:localproof} gives the multiplier \(C_d|\omega|^{2\theta}|\omega^\alpha|^2\) for each derivative of order \(|\alpha|=m\), giving the same bound.

With \(m=\lceil s\rceil-1\), Lemma~\ref{lem:approx} gives \(e_C(u)\le C_d|C|E_C(u)\). The preceding seminorm estimate bounds each \(E_C(u)\) by \(C_d\kappa a^d\norm u_{\HH}\). Cauchy--Schwarz over the \(2^{nd}\) cubes at depth \(n\) also gives
\[
 \sum_{C\in\mathcal D_n}e_C(u)
 \le C_d 2^{-nd/2}
       \left(\sum_{C\in\mathcal D_n}E_C(u)^2\right)^{1/2}
 \le C_d\kappa a^d 2^{-nd/2}\norm u_{\HH}.
\]
Since \(a^d\le H\), summing the geometric series allows us to choose \(L=C_d\kappa H\) large enough that \(D\le L\) and, for every \(u\in\HH\),
\[
 e_C(u)\le L|C|\norm u_{\HH},
 \qquad
 \sum_{C\in\mathcal D}e_C(u)\le L\norm u_{\HH}.
\]

Fix a finite prefix of an execution of \eqref{eq:ucb}. Every positive gap \(\Delta_t=f^*-f(x_t)\) belongs to one interval \((q_j,2q_j]\), where \(q_j=BL2^{-j}\) and \(j\ge1\). We track the constants in the visit bound of Lemma~\ref{lem:criticalvisits}. Write \(s_t=\sigma_t(x_t)\) and \(u_t=(1-P_{t-1})k_{x_t}/s_t\) for \(s_t>0\), taking \(u_t=0\) otherwise. The nonzero directions are orthonormal, so the energies \(|\langle f,u_t\rangle_{\HH}|^2/B^2\) sum to at most one. Form consecutive blocks greedily with energy at most \(1/4\), taking each larger item as a singleton. Adjacent blocks have combined energy greater than \(1/4\), so four disjoint adjacent pairs are impossible. There are at most seven blocks.

For \(i\le t\) in an ordinary block, expansion along \(u_i,\ldots,u_t\) and Cauchy--Schwarz give the residual bound \(B\sigma_i(x_t)/2\) in \eqref{eq:blockresidual}. If both gaps lie in \((q_j,2q_j]\), optimism at \(i\) gives \(q_j<\Delta_i\le3Bs_i/2\). The maximizing inequality at \(i\) then gives
\[
 f(x_t)+B\sigma_i(x_t)/2\le f(x_i)+3Bs_i/2,
 \qquad
 \sigma_i(x_t)\le3s_i+2q_j/B\le6s_i,
\]
since \(f(x_i)-f(x_t)=\Delta_t-\Delta_i\le q_j\).

Put \(K=\dim\cP_m\). Suppose \(p=K+1\) such queries \(t_1<\cdots<t_p\) lie in one ordinary block and one cube \(C\). The matrix with entries \(u_{t_i}(x_{t_r})/s_{t_i}\) is upper triangular with diagonal one by orthogonality to past sections. Its upper entries have absolute value at most six since \(|u_{t_i}(x_{t_r})|\le\sigma_{t_i}(x_{t_r})\). Replacing each direction by a best polynomial approximant on \(C\) gives a matrix of rank at most \(K\), with entrywise error at most \(\eta=3BL|C|/(2q_j)\). Take a null vector \(w\) of the polynomial matrix with \(\norm w_\infty=1\). The triangular matrix sends \(w\) to a vector of supremum norm at most \(p\eta\). Back substitution gives \(|w_i|\le p\eta+6\sum_{r>i}|w_r|\le p\eta 7^{p-i}\), so \eqref{eq:rankcontradiction} here requires
\[
 1\le (K+1)7^K\frac{3BL|C|}{2q_j}.
\]

Assign interval \(j\) to depth \(n=\lceil j/d\rceil+b\), using the boundary convention of Section~\ref{sec:critical}. Choose an integer \(b=b(d)\ge0\) with \((K+1)7^K(3/2)2^{-db}<1\). At this depth \(BL|C|/q_j=2^{j-nd}\le2^{-db}\), so each ordinary block contributes at most \(K\) queries per cube and interval. A singleton obeys the same bound. Each depth represents at most \(d\) intervals, giving multiplicity \(N=7dK\). Also \(dn-j\le db+d-1\), so every assigned gap is at most \(2q_j\le 2^{db+d}BL|C|\). For \(g=f^*-f\), invariance under addition of constants and change of sign gives \(\sum_C e_C(g)=\sum_C e_C(f)\le BL\). Lemma~\ref{lem:charging} now applies with budget \(BL\), \(E=1\) and \(A=2^{db+d}\). All factors in \eqref{eq:charging-bound} depend only on \(d\), giving \(R_T\le C_d BL\) for every prefix and every tie choice. Combining this with \(R_T\le BDT\le2B\kappa T\) yields the asserted upper bound. The measurable deterministic choice in Appendix~\ref{sec:pair} is admissible in the minimax problem, giving \(V_T\le U_T\).

For \(a\le1\), use the two signs of \(f=B(k_{e_1}-k_0)/\norm{k_{e_1}-k_0}_{\HH}\). The first query has the same law for both signs. Its two expected gaps sum to \(\max_Q f-\min_Q f\), which is at least \(f(e_1)-f(0)=B\norm{k_{e_1}-k_0}_{\HH}\). One fixed sign therefore incurs expected regret at least \(c_d B\kappa H\) at the first query, and all subsequent gaps are nonnegative.

For \(a\ge1\), divide \(Q\) into \(M=m_0^d\) congruent cubes with \(m_0=\lceil2a\rceil\), denote their centers by \(z_j\), and put \(h=1/(3m_0)\). Fix a nonnegative smooth bump \(\psi\) compactly supported in the open unit ball with maximum one. The functions
\[
 f_j(x)=\beta B\kappa\,\psi((x-z_j)/h),\qquad 1\le j\le M,
\]
have disjoint supports in the cube interiors. The modulus of the Fourier transform of the translated and scaled bump is \(\beta B\kappa h^d|\widehat\psi(h\omega)|\). Dividing its square by \(S_a\), integrating, and substituting \(v=h\omega\) bounds the squared full-space norm by
\[
 C_d\beta^2 B^2(ah)^{-2d}
 \int_{\R^d}((ah)^2+|v|^2)^s|\widehat\psi(v)|^2\,dv ,
\]
using \(2s=3d\). Since \(2a\le m_0\le3a\), we have \(1/9\le ah\le1/6\). Rapid decay of \(\widehat\psi\) thus permits a fixed \(\beta=\beta_d>0\) for which every full-space norm, and hence every restricted norm, is at most \(B\).

Put \(n=\min\{T,\lfloor M/2\rfloor\}\). Conditional on the policy seed, its first \(n\) queries under the zero objective meet at most \(n\) supports. For each missed support, the exact reports under \(f_j\) are zero along this trajectory, so induction gives the same queries and a loss of \(n\beta B\kappa\). Averaging over a uniform index independent of the seed and then over the seed gives one fixed \(f_j\) with expected regret at least \(n\beta B\kappa/2\). Since \(M\ge(2a)^d\) and \(\lfloor M/2\rfloor\ge M/3\) for \(M\ge2\), this yields the required lower bound for every \(T\). Finally, every finite exact execution extends by further maximizing choices. Nonnegativity of the gaps therefore identifies the worst lifetime regret with \(\sup_{T\ge1}U_T\), proving the coefficient bound.
\end{proof}

If the spectral prefactor \(c\) in \(S_a(\omega)=c(a^2+|\omega|^2)^{-s}\) is held fixed, integration gives \(\kappa=\sqrt{cZ_d}\,a^{-d}\). Substitution in Theorem~\ref{thm:extension} gives a lifetime coefficient of order \(\sqrt c\) for \(a\ge1\). For \(0<a\le1\) it has order \(\sqrt c\,a^{1-d}\) in dimensions \(d\ge2\) and \(\sqrt{c\log(e/a)}\) in dimension one.

\section{Comparison with other search rules}
\citet[Thm.~2 and Cor.~3]{defreitas} prove bounded cumulative
regret on a lattice under a Gaussian process sample-path model
and local assumptions at the maximizer. For random exploration
in shrinking regions, \citet[Cor.~4.4]{reds} use geometric
assumptions on upper level sets to obtain a high-probability
bound of \(O((\log T)^{5/2})\) at \(\nu=d\).
The proof of Theorem~\ref{thm:critical} controls overlap across
scales using the values of a single gap function on nested cubes.
It requires no geometric assumptions on upper level sets and
applies to every function in the ball, even when the set of
maximizers has positive dimension. The local approximation estimates
use the restriction of a Euclidean Mat\'ern kernel to the cube.
The Whittle--Mat\'ern kernel in \citet[Thm.~1]{graph} is defined
on a metric graph.

\citet[Thms.~4.1--4.2]{pe} analyze phased elimination for
cumulative regret and maximum variance reduction for simple regret.
\citet[Thm.~1]{munos} uses the size of the near-optimal region
to control a final recommendation, and \citet[Thm.~6.3]{vp}
bound the loss of the best observation under EI. On our affine
example this last loss vanishes in finite time while the average
loss per query remains of order \(B\).

Theorem~\ref{thm:acquisition} measures the cost of approximately
maximizing the GP-UCB score computed from exact past observations.
In Theorem~\ref{thm:accuracy} the reports themselves may be
inaccurate. The separate interpolation policy uses the time test
and the announced tolerance \(a_t\) to decide before each query
whether to keep the reply. On waiting rounds it discards even
exact replies. The true loss of each such query still counts
in \eqref{eq:accuracy}.

\section{Local Sobolev approximation}\label{sec:localproof}
\begin{proof}[Proof of Lemma~\ref{lem:approx}]

Work first on the unit cube. Subtract the polynomial of degree \(m\) that sets the mean of every derivative of order at most \(m\) of the residual to zero. Solve for its coefficients in descending total degree. At each fixed order the corresponding derivatives of the homogeneous part are constants. In the integer case ordinary Poincar\'e bounds the residual derivatives of order \(m\) by the order-\(s\) seminorm. In the fractional case apply fractional Poincar\'e to each order-\(m\) derivative: for a mean-zero \(v\), Jensen's inequality bounds the \(p\)th power of its \(L^p\) norm by the integral of \(|v(x)-v(y)|^p\) over pairs. On the unit cube this integral is at most a constant times the \(p\)th power of the fractional seminorm. Successive applications of ordinary Poincar\'e bound the lower derivatives. Sobolev embedding at \(s>d/p\) bounds the supremum of the residual by this full norm. Rescaling to a cube of side \(h\) gives the factor \(h^{s-d/p}\). For the second inequality, disjoint interiors partition the single integrals in the integer case. In the fractional case the sums use only pairs in the same cube and the integrands are nonnegative.
\end{proof}

For the Hilbert-space case used in Section~\ref{sec:gp}, the
following details give a direct check at fractional smoothness and
an elementary way to obtain the required uniform norm bound.
Fix \(s=3d/2\), \(m=\lceil s\rceil-1\).

The restricted Mat\'ern RKHS is continuously embedded in
$W^{s,2}(Q)$, with norm bound depending only on $d,k$.
Take the minimum-norm full-space extension \citep[Lemmas~1--3]{bull}.
Its squared Fourier norm with weight $(1+|\omega|^2)^{\nu+d/2}$ is bounded by a constant times the squared restricted RKHS norm, by the spectral density in the model.
For noninteger $s=m+\theta$, the fractional seminorm follows directly
from Plancherel and
\[
 \int_{\R^d}\frac{|e^{i\omega\cdot z}-1|^2}{|z|^{d+2\theta}}\,dz
 =c_{d,\theta}|\omega|^{2\theta},\qquad 0<\theta<1.
\]
The constant is finite by splitting at $|z|=1$; restriction only
decreases the integrals defining the Sobolev norm.

For integer $s$, put
$E_C(u)^2=\sum_{|\alpha|=s}\norm{D^\alpha u}_{L^2(C)}^2$.
For $s=m+\theta$ put
\[
 E_C(u)^2=\sum_{|\alpha|=m}\int_C\int_C
 \frac{|D^\alpha u(x)-D^\alpha u(y)|^2}
 {|x-y|^{d+2\theta}}\,dx\,dy.
\]

Take \(v=u-P\) with the vanishing derivative averages in the
preceding proof. At each order, the identity
\(D^\alpha x^\alpha=\alpha!\) determines the corresponding coefficient
after higher orders have been fixed.

At fractional order, Jensen's inequality gives, for $|\alpha|=m$,
\[
 \norm{D^\alpha v}_2^2
 \le\int_Q\int_Q|D^\alpha u(x)-D^\alpha u(y)|^2\,dx\,dy
 \le d^{(d+2\theta)/2}[D^\alpha u]_{W^{\theta,2}(Q)}^2.
\]
At integer order $s=m+1$, Poincar\'e's inequality instead bounds
these mean-zero derivatives by the derivatives of order $s$.
Applying the same mean-zero inequality successively at lower orders
shows $\norm v_{W^{m,2}(Q)}\le C_dE_Q(u)$.

Here $m\ge d$, so an elementary tensor integral identity controls
the uniform norm. In one dimension,
\[
 v(x)=\int_0^1v(t)\,dt+\int_0^1
 \bigl(\mathbf1_{\{t\le x\}}-(1-t)\bigr)v'(t)\,dt.
\]
Iterating in all coordinates and using that the displayed kernel has
absolute value at most one gives
$\norm v_\infty\le\sum_{\alpha\in\{0,1\}^d}\norm{D^\alpha v}_1
\le C_dE_Q(u)$.
Smooth approximation gives the same inequality for Sobolev functions
and their continuous representatives. Rescaling to $C$ multiplies
$E_C$ by $h^{s-d/2}=h^d$, proving the local estimate.

\section{Interpolation on the continuous domain}\label{sec:policy}

The interpolation argument also gives the minimax rate for a
larger family of smoothness classes. The learner knows the class
parameters and the norm bound.

We retain \(\nu=s-d/p\), \(1<p<\infty\) and \(s>d/p\) from
Section~\ref{sec:critical}.

\begin{theorem}\label{thm:sobolev}
For every \(d\ge1\), \(1<p<\infty\), \(s>d/p\) and \(B>0\), there are constants \(0<c\le C<\infty\) depending only on \(d,s,p\) and an anytime deterministic policy \(\pi_0\) such that, with \(\gamma=\max(1-\nu/d,0)\), for every \(T\ge1\),
\begin{equation}\label{eq:minimax}
\begin{gathered}
cBT^\gamma\ \le\ \inf_\pi\sup_{f\in\mathcal F_{s,p}(B)}\E_\pi R_T(\pi,f)\\
\le\ \sup_{f\in\mathcal F_{s,p}(B)} R_T(\pi_0,f)
 \ \le\ CBT^\gamma .
\end{gathered}
\end{equation}
In particular the worst-case sum of losses over all trials is finite when \(\nu=d\).
\end{theorem}

Taking \(p=2\) gives the Mat\'ern minimax rate for all \(\nu>0\).

Appendix~\ref{sec:lower} proves the lower bound.

\citet[Thm.~4]{singh} considers Besov smoothness \(s\) and
integrability \(p\) when \(0<s-d/p\le1\). At the critical value in
dimension \(d>1\), the difference \(s-d/p=d\) exceeds that range.
On the interval at \(\nu=1\), the worst first difference in the
unit Mat\'ern ball has order \(h\sqrt{\log(1/h)}\).
Lemma~\ref{lem:increments} explains how to control losses at this
smoothness without a common Lipschitz constant.

We prove the upper bound of Theorem~\ref{thm:sobolev} using an
exact-feedback version of the interpolation policy. There is no
grid and each polynomial is fitted on a compact subset of a cube.

It is possible to interpolate a polynomial on any nonempty compact \(S\subset C\) using only evaluations in \(S\). Take a basis \(p_1,\ldots,p_r\) of the restricted space \(\cP_m|_S\). This space has \(1\le r\le K\). Distinct polynomials may have identical restrictions. Choose \(r\) points in \(S\) that maximize the absolute value of the determinant of \((p_j(x_i))_{ij}\). These are Fekete nodes for this restriction. The determinant argument also gives a barycentric spanner of the evaluation vectors \citep[Prop.~2.2]{ak}. A positive maximum exists because the evaluations on \(S\) span the dual and \(S^r\) is compact.

\begin{lemma}\label{lem:fekete}
The polynomial interpolant \(I_S f\), as a function on \(S\), obeys
\[
       \norm{I_S f-f}_{\infty,S}\le(1+K)e_C(f).
\]
\end{lemma}
\begin{proof}
Each cardinal function is a ratio of two determinants, with one node replaced by the argument \(x\in S\). The maximizing determinant bounds its absolute value by one \citep{sommariva}. The interpolation operator has norm at most \(r\) and reproduces every restriction. Subtract any approximant in \(\cP_m\) and take the infimum.
\end{proof}

Start at level zero with the single set \(S_Q=Q\). At each level \(l\), visit in a fixed order the boxes with a nonempty surviving set \(S_C\). Evaluate at the Fekete nodes of \(S_C\) and form \(I_C=I_{S_C}f\). Once the whole level is evaluated, compute
\begin{equation*}
 H_l=\max_{C:S_C\ne\varnothing}\ \max_{x\in S_C} I_C(x),\qquad
 \epsilon_l=(1+K)JB\,2^{-l\nu}.
\end{equation*}
For each closed dyadic child \(D\) of \(C\) set
\[
 S_D=D\cap S_C\cap\{x:I_C(x)\ge H_l-2\epsilon_l\}.
\]
The restriction \(I_C\) may be represented by any polynomial with those values on \(S_C\). The sets stay compact. Each is obtained by finitely many polynomial inequalities. One may fix the monomial order, take the first independent restricted monomials and break ties between maximizing node tuples lexicographically. These choices describe a deterministic policy in exact arithmetic. Shared faces can occur in the candidate sets of several boxes. Each box has its own parent and may count a boundary evaluation again.

\begin{lemma}\label{lem:gaps}
At every level at least one candidate set contains a maximizer of \(f\). There is \(A=A(d,s,p)\) such that for every active \(C\in\mathcal D_l\) and every \(x\in S_C\),
\[
      0\le g(x):=f^*-f(x)\le A B\,2^{-l\nu}.
\]
\end{lemma}
\begin{proof}
By Lemmas~\ref{lem:approx} and \ref{lem:fekete}, \(|I_C-f|\le\epsilon_l\) on \(S_C\). If an optimizer belongs to a candidate set, \(f^*-\epsilon_l\le H_l\le f^*+\epsilon_l\). Its interpolated value is at least \(H_l-2\epsilon_l\), so it survives into a child. Every surviving value has \(f(x)\ge H_l-3\epsilon_l\ge f^*-4\epsilon_l\). Induction from the root proves the two conclusions for positive levels with \(A=4\cdot 2^\nu(1+K)J\). Increase \(A\) to bound \(2\norm f_\infty/B\) at the root by Sobolev embedding.
\end{proof}
At most \(K\) evaluations occur per active box. There are finitely many per level and at least one. Consequently the policy defines a sequence of evaluations for all time, even if a single optimizer has already been isolated.

\begin{corollary}\label{cor:critical-policy}
At \(\nu=d\), the policy in Appendix~\ref{sec:policy} has total regret \(O_{d,s,p}(B)\), including every incomplete-level prefix.
\end{corollary}
\begin{proof}
Set \(g=f^*-f\). Since constants belong to \(\cP_m\), \(e_C(g)=e_C(f)\); no bound on the full norm of \(g\) is needed. Lemma~\ref{lem:approx} and H\"older's inequality over a full dyadic level give
\begin{equation*}
 \sum_{C\in\mathcal D_l}e_C(f)
 \le J2^{-ld}\,2^{ld(1-1/p)}B
 =JB\,2^{-ld/p}.
\end{equation*}
Thus \eqref{eq:charging-error} holds with \(E=J/(1-2^{-d/p})\).
Assign each positive-gap evaluation to the box being processed. Lemma~\ref{lem:gaps} gives \eqref{eq:charging-assignment} with \(N=K\) and its fixed gap constant \(A\). Lemma~\ref{lem:charging} now applies. A repeated boundary evaluation is charged to its own processing box, and zero-gap repetitions have no cost.
\end{proof}

\subsection{Other smoothness levels}\label{sec:other}
The continuous exact-feedback policy, using its specified value of \(\nu\), gives the remaining upper bounds without the critical charging argument. If \(\nu>d\), the full level costs at most \(KAB 2^{-l(\nu-d)}\), summable over all levels. If \(0<\nu<d\), set \(l_0=\lceil\log_2(T)/d\rceil\). The total over levels \(l<l_0\) is at most a constant times \(B2^{l_0(d-\nu)}\). Every later evaluation costs at most \(AB2^{-l_0\nu}\), and at most \(T\) evaluations occur before the prescribed horizon. These two terms give the exponent in \eqref{eq:minimax}.

Together with Appendix~\ref{sec:lower}, this completes the proof of
Theorem~\ref{thm:sobolev}.

\section{Bit complexity and the representation of tolerances}\label{sec:complexity}

The time test in the grid policy limits the number of points that must be enumerated in the implementation of Theorem~\ref{thm:bits}.
\begin{proof}
For an initialized level by round $t$, $2^{\lfloor ld/2\rfloor}\le t$, so $ld<2\log_2 t+2$. There are $(2^{2dl}+1)^d=O_d((t+1)^{4d})$ grid points. Coordinates have at most $2dl$ fractional bits, and bounded processing reports on the $v_l$ mesh have at most $dl$ fractional bits. The level counter can increase only following a measurement. Even a pending level needs only a time test with its integer exponent, before any allocation.

Enumerate the grid once per initialized level and group the eligible points using integer parent indices. Rank tests can use minors of order at most $K$. For each basis the determinant search requires at most $|D_l|^K$ tuples per box, and each determinant has fixed order. A monomial of total degree at most $m$ has denominator dividing $2^{2dlm}$. Scaling each matrix row by this denominator gives integer entries of bit length $O_{d,m}(1+l)$, and the determinants and all replacement minors have the same order of bit length. A nonzero unscaled determinant has magnitude at least $2^{-2dlmr}$ for $r$ rows. Hence exact comparisons suffice even on thin sets. Form each score from current-level data using these ratios and at most $K$ bounded mesh values, rounding the score once if desired. The parent table stores membership alone, so denominators from different levels never multiply. Integer arithmetic on the resulting $O_{d,k}(\log(T+1))$-bit quantities, including membership and threshold comparisons, takes polynomial time. There are at most $T$ initialized levels by time $T$.

With selectable accuracy, request $b v_l$ on each processing query once the time test passes. All other queries are time waits. The processing and time-wait bounds in the upper-bound proof sum to $O(B)$. Since $v_l>1/(4t^2)$ at every admitted round, a sufficient level-independent choice is normalized dyadic accuracy $2^{-\lceil 2\log_2(t+1)\rceil-2}$. More generally, a prescribed $a_t=B/(t+1)^{1+\rho}$ for fixed $\rho>0$ suffices by \eqref{eq:accuracy}. These choices specify the precision behind the logarithmic bit bound.
\end{proof}

The input bound is on the bits used by the stated protocol. If the normalized announcement $a_t/b$ is rational, cross multiplication gives an exact comparison with $v_l$, with the input length included in the cost. Reading an entire unbounded input stream would add its length, including discarded replies if they must be read. A real name for an arbitrary envelope need not decide equality at a dyadic threshold. The scale bit resolves that case before play. The bit count excludes the physical cost of producing a measurement and any external conversion to normalized units. If the radius is passed in an unnormalized encoding, reading it also incurs its encoding length.

Using an announced upper bound $\widehat a_t$ instead of $a_t$ gives \eqref{eq:accuracy} with $\widehat a_t$ in the sum. To charge a smaller target $a_t$, it suffices that $a_t\le\widehat a_t\le c_1 a_t+e_t$ with $c_1\ge1$, $e_t\ge0$ and $\sum_t e_t=O(B)$. Indeed $\min(B,\widehat a_t)\le c_1\min(B,a_t)+e_t$. At $a_t=0$ the encoding must give zero if $e_t=0$, and otherwise can spend at most $e_t$. With no such relation, an announcement of $2B$ forever at $b=B$ keeps the policy at its initial corner even for exact measurements. An affine objective increasing away from that corner gives linear loss.

\subsection{Exact continuous choices on a real machine}\label{sec:cad}
Theorem~\ref{thm:bits} computes a discrete policy. Reproducing the lexicographic continuous policy of Appendix~\ref{sec:policy} has a different operation count. At critical smoothness, permit ordered real arithmetic and a primitive that materializes a specified ordered real root of a bounded-degree univariate polynomial over the current real registers, at unit cost. The exact responses and model constants are input registers. At fixed dimension this machine computes the continuous policy through $T$ queries in polynomially many operations.

Indeed, a surviving set has box constraints and at most $T$ ancestral polynomial inequalities of degree at most $m$. To test a restricted monomial family for independence, ask whether its evaluation determinant is nonzero somewhere on a tuple of points in the set. A maximizing tuple is defined by membership and by comparison of the squared determinant against every competing tuple. Among equal maximizers require lexicographic minimality. The selected tuple is a singleton by compactness. A polynomial maximum over a surviving set has the same description with a value variable. The number of variables in each formula is bounded in terms of $d,K$, independent of $T$.

A sign-invariant cylindrical algebraic decomposition for such a formula has polynomially many projection, lifting and sign operations in the number of input polynomials when degree and variable count are fixed \citep{bpr}. In a projection using coefficients, subresultants and pairwise resultants of individual polynomials, each projection step bounds the new degrees by a function of the old degree. The fixed number of steps therefore also bounds the lifting degrees independently of $T$. A singleton output is a sequence of point sections and its coordinates can be materialized in succession by the root primitive. Take maxima across the finite list of cells by comparisons. Test children lazily, visiting at most $2^d$ per completed parent, each of which used a query. This also covers a prefix ending partway through a level. The semialgebraic selections are Borel in the earlier exact reports, as are their finite compositions. The operation count uses unit-cost root extraction and real inputs. The rational bit bound belongs to the grid policy.

\section{A two-query bound and extensions to other domains}\label{sec:pair}
For \(0<\nu<2\) a direct analysis of GP-UCB compares just two
queries. It controls both losses in terms of the distance between
their preimages under a smooth parametrization. This geometric
argument extends to polytopes and to periodic kernels. Related
distance arguments for Lipschitz functions appear in \citet{ozaki}. At \(\nu=1\) a common Lipschitz constant is unavailable.
We return to the exact evaluations and kernel norm bound of
Section~\ref{sec:model}.

\begin{theorem}\label{thm:main}
For every $d\ge1$, $0<\nu<2$ and $T\ge1$, write $p=\max\{1-\nu/d,0\}$. There exist constants $c_k,C_k>0$ depending only on $d$ and the fixed kernel such that
\[
 c_kBT^p\le\inf_\pi\sup_{\norm f_{\HH}\le B}\mathbb E_\pi R_T
 \le\sup_{\norm f_{\HH}\le B} R_T(\mathrm{GP\text{-}UCB},f)
 \le C_kBT^p .
\]
The lower bound permits arbitrary randomized policies. The middle inequality uses a measurable deterministic choice in \eqref{eq:ucb}. The final bound holds pathwise for every choice of maximizers.
\end{theorem}

Such a deterministic policy can be obtained by recursively bisecting the cube and retaining the first closed subcube on which the maximum is attained. On each fixed subcube the maximum is the supremum over a countable dense set by continuity. Each of these scores is measurable in the history, since the Gram pseudoinverse is a Borel function of the matrix (by regularization). The nested cubes shrink to a single maximizing point, a measurable limit of their centers.

At smoothness two, a logarithmic factor enters the
second-difference estimate used in the pairwise argument.

\begin{theorem}\label{thm:two}
At smoothness $\nu=2$, GP-UCB has cumulative regret at most
\[
 C_kB\begin{cases}
 1,& d=1,\\
 T^{1-2/d}\sqrt{\log(eT)},&d\ge2 .
 \end{cases}
\]
\end{theorem}

On the square, Theorem~\ref{thm:critical} gives a
constant upper bound. In dimensions \(d>2\) the lower bound in
Appendix~\ref{sec:lower} is \(c_kBT^{1-2/d}\) at \(\nu=2\).
The ranked uncertainties of \citet{vp} give the matching power on
the cube in these dimensions. We include the pairwise estimate for
its applications to the domains below.

\subsection{Optimistic functions and their increments}
\begin{lemma}\label{lem:witness}
At every query $y$ there is a function $g\in\HH$ agreeing with $f$ at all earlier queries, satisfying $\norm g_{\HH}\le\sqrt2B$ and $g(y)=\max_Q g\ge f^*$.
\end{lemma}
\begin{proof}
The acquisition equals the pointwise supremum of $m+v$ for $v$ perpendicular to the past span and $\norm v\le B$. This family contains $f$. At $y$, $v=B(1-P)k_y/\sigma(y)$ attains the supremum when $\sigma(y)>0$. Use $v=0$ when $\sigma(y)=0$. Since $y$ maximizes the envelope, the resulting $g=m+v$ attains its maximum there. Orthogonality gives the norm bound. At each earlier query $x_i$, the identity $v(x_i)=\langle v,k_{x_i}\rangle=0$ gives agreement with the data.
\end{proof}

For $1\le\nu\le2$ we bound the drop from the maximum of the
optimistic function by a centered second difference. This requires
reflecting the earlier query about the later one, and the reflected
point may lie outside the cube. To make both directions of reflection
available, we use the flat torus $\TT^d=\R^d/\mathbb Z^d$ with the
shortest Euclidean distance modulo integer translations. Parametrize
the cube by the onto map
\begin{equation*}
 \Phi(s)_j=(1-\cos(2\pi s_j))/2,\qquad j=1,\ldots,d .
\end{equation*}
Every objective and every function in Lemma~\ref{lem:witness} is pulled back by this same map. The queries made by the algorithm remain the points in \eqref{eq:ucb}.

\begin{lemma}\label{lem:increments}
Let $G=g\circ\Phi$ for $g\in\HH$. Uniformly in $s\in\TT^d$ and $0<|h|\le1/4$, the following estimates hold with constants depending only on $k,d$:
\begin{align*}
 |G(s+h)-G(s)| &\le C\norm g_{\HH}|h|^\nu &&(0<\nu<1),\\
 |G(s+h)+G(s-h)-2G(s)| &\le C\norm g_{\HH}|h|^\nu &&(1\le\nu<2),\\
 |G(s+h)+G(s-h)-2G(s)| &\le C\norm g_{\HH}|h|^2\sqrt{\log(e/|h|)} &&(\nu=2).
\end{align*}
At $\nu>1$ all first differences are bounded by $C\norm g_{\HH}|h|$.
\end{lemma}
\begin{proof}
First consider increments inside $Q$. The squared norm of the associated difference of kernel sections is its Gram form, equivalently the integral of the squared Fourier multiplier against $S$. By Cauchy--Schwarz this bounds the squared increment divided by $\norm g_{\HH}^2$. For a first difference over length $r\le1/2$, the squared multiplier is bounded by $4\min\{(r|\omega|)^2,1\}$. For a centered second difference use $16\min\{(r|\omega|)^4,1\}$. With $q=1,2$, respectively, the resulting radial integral is bounded by a constant times
\[
 r^{2q}+r^{2q}\int_1^{1/r}u^{2q-2\nu-1}\,du
 +\int_{1/r}^\infty u^{-2\nu-1}\,du.
\]
After taking square roots the bound is $O(r^\nu)$ for $\nu<q$, $O(r^q\sqrt{\log(e/r)})$ for $\nu=q$, and $O(r^q)$ for $\nu>q$. Larger displacements cost at most a constant by boundedness of $k_x$. At $\nu=1$ the first-difference logarithm cannot in general be discarded: in one dimension the square of the section difference norm is bounded below by $c r^2\log(1/r)$ by integrating on $[1,1/r]$, where $|e^{i\omega r}-1|\ge c'|\omega r|$. The normalized section difference attains that evaluation norm.

Write $a=\Phi(s+h),\,b=\Phi(s-h),\,z=\Phi(s)$ and $m_0=(a+b)/2$. Bounded first and second derivatives of $\Phi$ imply $|a-b|\le C|h|$ and $|m_0-z|\le C|h|^2$. The midpoint $m_0$ belongs to the cube by convexity. Decompose the second difference as
\[
 [g(a)+g(b)-2g(m_0)]+2[g(m_0)-g(z)] .
\]
The first bracket is a centered second difference on the cube. For $\nu>1$ the second bracket is $O(\norm g_{\HH}|h|^2)$ by the first-difference bound. At $\nu=1$ it is $O(\norm g_{\HH}|h|^2\sqrt{\log(e/|h|)})$, hence $O(\norm g_{\HH}|h|)$. This proves all second-difference claims. The first-difference claims follow from Lipschitz continuity of $\Phi$.
\end{proof}

\subsection{From pairs of trials to cumulative regret}
Fix one preimage on $\TT^d$ for each distinct query in $Q$. The same point always receives the same preimage. Let $\Delta(s)=f^*-(f\circ\Phi)(s)$. At a repeated query \eqref{eq:ucb} equals the known value and its maximum is at least $f^*$, so the loss there vanishes. We retain the first visit to each location.

\begin{lemma}\label{lem:pair}
Consider any two retained queries with preimages a distance $r\le1/4$ apart. Both losses are bounded by $C_kB r^\nu$ if $0<\nu<2$, and by $C_kB r^2\sqrt{\log(e/r)}$ if $\nu=2$.
\end{lemma}
\begin{proof}
Let $x$ denote the earlier preimage and $y$ the later one. For the later query take $G=g\circ\Phi$ from Lemma~\ref{lem:witness}. It has its global maximum at $y$, agrees with $f\circ\Phi$ at $x$, and $G(y)\ge f^*$. For $\nu<1$,
$\Delta(x)\le G(y)-G(x)$ and
$\Delta(y)\le\Delta(x)+|(f\circ\Phi)(x)-(f\circ\Phi)(y)|$.
Lemma~\ref{lem:increments} gives the assertion.

For $1\le\nu\le2$, choose a shortest displacement from $x$ to $y$. Both reflections exist on the torus. Then
\[
 \Delta(x)\le G(y)-G(x)
 \le 2G(y)-G(x)-G(2y-x).
\]
In the other direction, $\Delta\ge0$ gives
\[
 \Delta(y)\le\Delta(y)+\Delta(2x-y)
 \le 2\Delta(x)+|\Delta(y)+\Delta(2x-y)-2\Delta(x)|.
\]
Both absolute second differences are controlled by Lemma~\ref{lem:increments}, the first for $g$ and the second for $f$.
\end{proof}

\begin{proof}[Upper bounds in Theorems~\ref{thm:main} and~\ref{thm:two}]
If there is just one retained query, its loss is $O(B)$. Otherwise let $r_i$ be the distance of the $i$th preimage to its closest other retained preimage, capped at $1/4$. Open balls of radii $r_i/2$ are disjoint: the distance between two centers is at least the larger of their radii before division by two. These balls are Euclidean on the unit flat torus, so $\sum_i r_i^d\le C_d$. Lemma~\ref{lem:pair} bounds the loss at each query using a nearest neighbor in either time direction. If its true nearest-neighbor distance exceeds the cap, use boundedness of the kernel to pay $O(B)$, which obeys the same estimates at $r_i=1/4$.

For $0<\nu<d$, H\"older's inequality gives $\sum_i r_i^\nu\le T^{1-\nu/d}(\sum_i r_i^d)^{\nu/d}$. For $\nu\ge d$ and $\nu<2$, $\sum_i r_i^\nu\le \sum_i r_i^d$. This proves the first upper bound. For $\nu=2$ and $d=1$, $r^2\sqrt{\log(e/r)}\le C r$. For $d\ge2$, split at $r=T^{-1/d}$. Above this threshold the square root is $O_d(\sqrt{\log(eT)})$, and $\sum_i r_i^2\le C_d T^{1-2/d}$. Below the threshold, the function $r^2\sqrt{\log(e/r)}$ is increasing on $(0,1]$, so at most $T$ terms each cost $T^{-2/d}\sqrt{1+d^{-1}\log T}$. This proves Theorem~\ref{thm:two}.
\end{proof}

\subsection{Other domains}

\begin{corollary}\label{cor:poly}
Theorems~\ref{thm:main} and~\ref{thm:two} hold on every fixed full-dimensional compact polytope in $\R^d$, with constants allowed to depend on the polytope.
\end{corollary}
\begin{proof}
Triangulate the polytope into finitely many closed $d$-simplexes and assign each distinct trial to one simplex containing it, using a fixed tie rule. Any simplex with vertices $v_0,\ldots,v_d$ is the image of $[0,1]^d$ under the polynomial map
\[
 (t_1,\ldots,t_d)\longmapsto
 \sum_{j=1}^d v_{j-1}t_j\prod_{\ell<j}(1-t_\ell)
 +v_d\prod_{\ell=1}^d(1-t_\ell).
\]
Its coefficients attain every barycentric coordinate vector: allocate the first coefficient, then allocate the second coefficient as a fraction of the remaining mass, continuing until the remainder vanishes or all coefficients have been assigned. Compose this map with $\Phi$. Each resulting torus map has bounded first and second derivatives, and the midpoint used in Lemma~\ref{lem:increments} stays in the simplex. At any trial the optimistic witness still dominates the global optimum and is maximized at that trial on its assigned simplex. Apply Lemma~\ref{lem:pair} within each group and sum the packing bounds. There are only finitely many groups, and singleton groups cost $O(B)$ apiece. The lower-bound bumps fit inside a fixed smaller cube in the interior. For distinct $u,v$ in the polytope, use the two objectives $\pm F$ with the same center, $F=B k_u/\sqrt{k(u,u)}$. Their first-query regrets sum in expectation to $\max F-\min F\ge B[k(u,u)-k(u,v)]/\sqrt{k(u,u)}>0$.
\end{proof}

The pairwise proofs of Theorems~\ref{thm:main} and~\ref{thm:two} also apply directly on the flat torus for a periodic Mat\'ern kernel with Fourier-series weights proportional to $(a^2+|n|^2)^{-\nu-d/2}$: the integer-frequency shell $2^j\le |n|<2^{j+1}$ has $O_d(2^{jd})$ terms, giving the increment bounds of Lemma~\ref{lem:increments} by the same split at frequency $1/r$. There the reflections are available in the original coordinates. For the lower bound, periodize each scaled bump in the interior of one fundamental cube. Its Fourier coefficients have magnitudes proportional to $bBh^{\nu+d}|\widehat\psi(2\pi h n)|$ at integer frequency $n$. Rapid decay bounds the squared periodic norm by $C b^2B^2 h^d\sum_{n\in\mathbb Z^d}(1+h|n|)^{-d-1}\le C' b^2 B^2$. Small fixed $b$ gives the same test family. For the constant lower bound, take the two signs of $cB\cos(2\pi x_1)$, with fixed $c>0$ small enough for the RKHS ball. The first query has the same law under both signs, and the two first-query gaps sum to $2cB$.

\section{Proof of the EI visit bounds}\label{app:ei}

Fix a horizon \(T>n_0\) and write \(\lambda=\nu/d\).
At each post-initial round \(i\) let \(P_{i-1}\) be the past
projection and write
\[
 P_{i-1}^\perp=1-P_{i-1},\quad
 \sigma_i(x)=\norm{P_{i-1}^\perp k_x}_{\HH},\quad
 s_i=\sigma_i(x_i),\quad J_i(x)=I_i(x)/B .
\]
In this appendix we use the normalized gaps
\[
 g(x)=(f(u)-f(x))/B,\qquad g_i=g(x_i),\qquad
 \beta_i=\min_{j<i}g_j,\qquad r(x)=\norm{x-u}_\infty .
\]
Constants \(c,C\) may change from line to line and depend only on
the parameters listed in Theorem~\ref{thm:ei}. The finite spectral
second moment for \(\nu>1\) gives
\[
 \norm{k_x-k_y}_{\HH}\le L\norm{x-y}_\infty,\qquad g(x)\le Lr(x).
\]
It also gives continuous differentiability of \(x\mapsto k_x\) in
Hilbert norm, by dominated convergence in the full-space spectral
representation followed by restriction. In particular, when
\(\gamma=1\), \(u\) must be a vertex. An interior coordinate would
allow displacements of both signs along that axis, forcing the
corresponding derivative of \(g\) to be both at least \(b\) and
at most \(-b\).

\subsection{Comparing EI values}

Let \(z_i(x)=((P_{i-1}f)(x)-b_{i-1})/B\), where \((P_{i-1}f)(x)\)
denotes evaluation of the interpolant at \(x\). By the interpolation
inequality,
\[
 J_i(x)=\E[(z_i(x)+\rho sZ)_+],\qquad
 |z_i(x)-(\beta_i-g(x))|\le s,\qquad s=\sigma_i(x).
\]
For \(s>0\),
\begin{equation}\label{eq:eitails}
 cs\exp(-C g(x)^2/s^2)\le J_i(x)
 \le(\beta_i-g(x))_++Cs .
\end{equation}
The lower bound follows by restricting to
\(2+g(x)/s\le\rho Z\le3+g(x)/s\). The upper bound holds also at
zero width. Set \(\eta=\Pr(\rho Z\ge2)>0\). On this event the
improvement at \(u\), in normalized units, is at least
\(\beta_i+\sigma_i(u)\), giving \(J_i(u)\ge\eta(\beta_i+\sigma_i(u))\).

Among the disjoint bumps of norm at most one in
Appendix~\ref{sec:lower}, at least one avoids the \(i-1<T\)
previous points. At its peak the width is at least \(cT^{-\lambda}\).
Since the gaps are bounded, maximality and \eqref{eq:eitails} give
\begin{equation}\label{eq:eifloor}
 J_i(x_i)\ge\exp(-C_0 T^{2\lambda}).
\end{equation}
A previously observed point has zero EI. Every unobserved point has
positive width by restriction of a sufficiently small bump centered
there. Thus \(s_i>0\), and at most one post-initial query has
\(g_i=0\).

For \(g_i>2\beta_i\) write \(a_i=g_i/s_i\).
The positive part defining \(J_i(x_i)\) is bounded by
\(s_i(1+\rho|Z|)\) and can be positive only if
\(1+\rho Z>a_i/2\). A Gaussian tail bound yields
\begin{equation}\label{eq:eidecay}
 \eta(\beta_i+\sigma_i(u))\le J_i(u)\le J_i(x_i)
 \le C s_i\exp(-c a_i^2).
\end{equation}
By \eqref{eq:eifloor} and \(s_i\le\kappa=\sqrt{k(x,x)}\),
and then by comparing EI at \(x_i\) and \(y\), we obtain
\begin{equation}\label{eq:eiratio}
 s_i\ge c g_i T^{-\lambda},\qquad
 \sigma_i(y)\le C s_i\max\{1,g(y)/g_i\}\qquad(y\in Q).
\end{equation}
Indeed, if the second bound failed with a sufficiently large
constant \(A\), then \eqref{eq:eitails} would give
\(J_i(y)\ge c A s_i\exp(-C a_i^2/A^2)>J_i(x_i)\).
All constants in \eqref{eq:eidecay} and \eqref{eq:eiratio} are
independent of the threshold used next. For \(\gamma>1\) we have
\(\beta_i=0\) by initialization, so these comparisons already
apply at every post-initial round.

\subsection{Linear gaps and the exceptional queries}\label{sec:eiexcept}

Assume \(\gamma=1\). For each fixed sufficiently large \(H\),
we show that all but \(O_H(1)\) post-initial queries satisfy
\[
 g_i>2\beta_i,\qquad a_i=g_i/s_i>H .
\]
This also controls rounds on which EI improves the incumbent.
Indeed, if \((1-\eta/2)\beta_i\le g_i\le2\beta_i\) and \(g_i>0\),
then \(\eta\beta_i\le J_i(x_i)\le\eta\beta_i/2+Cs_i\)
by \eqref{eq:eitails}, so \(g_i/s_i\le4C/\eta\).
Taking \(H\ge4C/\eta\), it suffices to count the positive gaps
satisfying either
\begin{equation}\label{eq:eiexcept}
 g_i/s_i\le H\qquad\text{or}\qquad g_i<(1-\eta/2)\beta_i.
\end{equation}

The count must be uniform even when an initial observation is
arbitrarily close to \(u\). The normalized secants \(w_x=(k_x-k_u)/g(x)\), \(x\ne u\), lie
in a compact set independent of \(f,u\). To see this, extend
\((k_{z+rh}-k_z)/r\) continuously to \(r=0\) by the directional
derivative on the compact parameter set
\(z,z+rh\in Q\), \(0\le r\le1\), \(\norm h_\infty=1\).
Multiplication by scalars in \([0,1/b]\) gives a compact set
containing the secants, since \(r(x)/g(x)\le1/b\).
Cover it by finitely many sets of diameter \(\varepsilon>0\)
and assign each secant to one such set.

Suppose two earlier queries in the same set as \(w_{x_i}\)
have positive gaps differing by a factor of at least two.
For either earlier index \(j\), we have
\(P_{i-1}^\perp w_{x_j}=-P_{i-1}^\perp k_u/g_j\).
The two vectors lie on the same ray, and one has at most half
the norm of the other. Their distance is at most \(\varepsilon\)
by contractivity of the projection, so the larger norm is at most
\(2\varepsilon\). Comparing either one to the current secant gives
\(\norm{P_{i-1}^\perp w_{x_i}}_{\HH}\le3\varepsilon\).
It follows that
\[
 \begin{aligned}
 z_i(u)-z_i(x_i)
 &=g_i-\langle f/B,P_{i-1}^\perp(k_u-k_{x_i})\rangle_{\HH}
 \ge (1-3\varepsilon)g_i,\\
 \sigma_i(u)-s_i&\ge-3\varepsilon g_i .
 \end{aligned}
\]
The convex function \((z,s)\mapsto\E[(z+\rho sZ)_+]\) has
gradient \((A_i,D_i)=(\Phi(t_i),\rho\phi(t_i))\) at
\((z_i(x_i),s_i)\), where \(t_i=z_i(x_i)/(\rho s_i)\) and
\(\Phi,\phi\) are the standard normal distribution function and
density. Under either condition in \eqref{eq:eiexcept},
\(t_i\ge-(H+1)/\rho\). Its supporting plane therefore gives
\[
 J_i(u)-J_i(x_i)\ge
 [A_i-3\varepsilon(A_i+D_i)]g_i>0
\]
for sufficiently small \(\varepsilon\) depending only on \(H,\rho\).
This contradicts maximality.

Fix the finite horizon \(T\). In each set containing exceptional
positive-gap queries, omit the last such query. If two remaining
exceptional gaps differed by a factor of two or more, those two
queries would contradict maximality at the omitted query by the
preceding argument. Thus all remaining exceptional gaps in that
set lie in \([G,2G)\) for their minimum \(G>0\), whenever the
remaining set is nonempty. Those satisfying the second condition in
\eqref{eq:eiexcept} decrease geometrically by a factor at most
\(1-\eta/2\), so their number is bounded. Queries satisfying the
first condition lie within distance \(2G/b\) of \(u\) and are
pairwise separated by at least \(G/(LH)\), since for \(j<i\)
\[
 G/H\le s_i\le\norm{k_{x_i}-k_{x_j}}_{\HH}
 \le L\norm{x_i-x_j}_\infty .
\]
Packing bounds their number independently of \(G,T,n_0\).
There are only finitely many covering sets, with their number
independent of the initial design and the horizon. Restoring at
most one omitted query per set and at most one zero-gap query proves
the uniform count on every finite prefix.

It also follows that every infinite run visits \(u\). Otherwise the
incumbent gap \(\beta_i\) could decrease only on the finitely many
exceptional rounds, and would eventually equal a constant \(\beta>0\).
On all sufficiently late rounds, \(g_i>2\beta\), so
\(\eta\beta\le J_i(u)\le J_i(x_i)\le Cs_i\) by
\eqref{eq:eitails}. But \(s_i\to0\), since infinitely many widths
bounded below would give an infinite separated subset of the compact
cube by the preceding distance inequality.

The first visit time cannot be bounded uniformly over initial
locations, even with one initial query. Take the affine objective
in Corollary~\ref{cor:separation} and initialize at
\(x_1=\varepsilon e_1\), where \(e_1\) is the first coordinate
vector and \(0<\varepsilon<1\). At every later round,
\(\beta_i\le c_1\varepsilon\) and
\(\sigma_i(0)\le\norm{k_0-k_{x_1}}_{\HH}\le L\varepsilon\).
Hence \(J_i(0)\le C\varepsilon\) by \eqref{eq:eitails}.
For any prescribed \(T\), choose \(\varepsilon\) so that
\(C\varepsilon<\exp(-C_0T^{2\lambda})\). By \eqref{eq:eifloor},
zero cannot maximize EI through round \(T\), regardless of how
ties are resolved.

Henceforth, in the linear case we count only rounds with \(g_i>2\beta_i\) and \(a_i>H\), adding the
\(O_H(1)\) exceptions once at the end.

\subsection{A local bound away from the maximizer}

In either case consider the rounds just retained, which all satisfy
\eqref{eq:eiratio}. Put \(m=\lceil\nu+d/2\rceil-1\) and
\(K=\dim\cP_m\). We claim that a dyadic cube of side \(h\) receives
at most \(K^2\) of these queries with \(g_i\ge a>0\) whenever
\begin{equation}\label{eq:eicube}
 h^\nu\le c_1 a T^{-\lambda}
\end{equation}
for a sufficiently small fixed \(c_1>0\).

Otherwise, take a chronological subsequence of length \(K+1\)
whose gaps are nondecreasing or strictly decreasing. Such a
subsequence exists because the two longest lengths of these types
ending at each query form distinct pairs, of which at most \(K^2\)
lie in \(\{1,\ldots,K\}^2\).
For the chosen indices set \(v_i=P_{i-1}^\perp k_{x_i}/s_i\).
These functions have norm one, vanish at all previous queries and
satisfy \(v_i(x_i)=s_i\), \(|v_i(y)|\le\sigma_i(y)\).
The matrix \(M_{ij}=v_i(x_j)/s_i\), indexed in chronological order,
is upper triangular with diagonal one. For decreasing gaps,
\eqref{eq:eiratio} bounds its upper entries by \(C\) in absolute
value. For nondecreasing gaps replace \(M_{ij}\) by \(g_iM_{ij}/g_j\)
to obtain the same bound. The inverse in either case has bounded
absolute row sums by back substitution.

By Lemma~\ref{lem:approx} with \(s=\nu+d/2\), integrability exponent
two, and the norm equivalence in Section~\ref{sec:critical}, each
\(v_i\) has a polynomial approximant of degree at most \(m\)
on the cube with uniform error at most \(Ch^\nu\).
Substituting these polynomials gives a matrix of rank at most \(K\)
even after row and column scalings. On both sides of the diagonal
the entrywise error is at most \(Ch^\nu T^\lambda/a\), since
\(s_i\ge c g_iT^{-\lambda}\) and both \(g_i,g_j\ge a\).
For \(c_1\) small enough the product of the inverse matrix and the
error has maximum absolute row sum less than one. This contradicts
the rank bound, proving the claim.

In particular, a shell \(R'<r(x)\le R\) has gaps at least
\(a=b(R')^\gamma\). Cover it by dyadic cubes of the largest side
\(h\le1\) satisfying \eqref{eq:eicube}. The number of retained
visits is bounded by
\begin{equation}\label{eq:eishell}
 C(1+(R/h)^d)\le C'\big(1+TR^d(R')^{-d\gamma/\nu}\big).
\end{equation}
The constant term becomes significant when the shell is small
enough to fit into a bounded number of cubes.

\subsection{The innermost cube for linear gaps}

Let \(\gamma=1\). For dyadic shells with \(R'=R/2\),
the second term of \eqref{eq:eishell} is of order \(TR^p\),
where \(p=d(1-1/\nu)\). At the scale \(R=T^{-1/p}\) this
becomes one. We bound all visits below a constant multiple of
this scale together.

Let \(h\) be the largest dyadic side at most
\(\varepsilon_0T^{-1/p}\) with \(0<\varepsilon_0\le1\).
Then \(D=h^{\nu-1}T^\lambda\le\varepsilon_0^{\nu-1}\).
The region \(r(x)\le h\) is a single corner cube since \(u\)
is a vertex. For a retained query in this cube, \eqref{eq:eiratio}
and \(g(x)\le Lr(x)\) give
\[
 \sup_{r(x)\le h}|v_i(x)|\le C s_i h/g_i.
\]
Uniform error \(O(h^\nu)\) alone can exceed the width at a point
very close to \(u\). Instead there is a polynomial \(q_i\in\cP_m\)
such that throughout this cube
\begin{equation}\label{eq:eianchor}
 q_i(u)=v_i(u),\qquad
 |q_i(x)-v_i(x)|\le Ch^{\nu-1}r(x),\qquad
 \norm{\nabla q_i}_\infty\le C s_i/g_i .
\end{equation}

Indeed, take approximants \(Q_l\) to \(v_i\) on the nested corner
cubes of side \(h_l=2^{-l}h\), with errors at most \(Ch_l^\nu\)
by Lemma~\ref{lem:approx}. On the smaller of each adjacent pair,
\(\norm{Q_{l+1}-Q_l}_\infty\le Ch_l^\nu\).
Polynomial norm equivalence and scaling give
\(\norm{\nabla(Q_{l+1}-Q_l)}_\infty\le Ch_l^{\nu-1}\)
there. For \(x\ne u\), stop at \(h_{l_*}\in[r(x),2r(x))\).
Telescoping the differences \(Q_l(x)-Q_l(u)\) to this level gives
\[
 |v_i(x)-v_i(u)-Q_0(x)+Q_0(u)|
 \le 2Ch_{l_*}^{\nu}+Cr(x)\sum_{l<l_*}h_l^{\nu-1}
 \le C'h^{\nu-1}r(x),
\]
since \(\nu>1\). In this telescoping sum each pair of successive
polynomials is compared on the smaller cube, which contains the
entire segment from \(u\) to \(x\).
Set \(q_i=Q_0-Q_0(u)+v_i(u)\).
The gradient of \(Q_0\) has norm at most
\(C(s_i/g_i+h^{\nu-1})\) by the supremum bound on \(v_i\).
Since \(h^{\nu-1}\le T^{-\lambda}\le Cs_i/g_i\), this proves
\eqref{eq:eianchor}.

Suppose that more than \(K^2\) retained queries lie in this cube.
Take \(K+1\) in chronological order with monotone gaps as before.
Consider the upper triangular matrix with diagonal one given by
\[
 M_{ij}=\frac{g_i v_i(x_j)}{s_i g_j}.
\]
For nondecreasing gaps its upper entries are bounded by
\eqref{eq:eiratio}. Substitution of \(q_i\) for \(v_i\) gives a
matrix of rank at most \(K\) with entrywise error bounded by
\[
 C(g_i/s_i)h^{\nu-1}r(x_j)/g_j\le C'D ,
\]
using \(g_j\ge b r(x_j)\). This contradicts invertibility for
sufficiently small \(D\).

For decreasing gaps, the factors \(g_i/g_j\) above the diagonal
can be arbitrarily large. Consider the matrix of rank at most \(K\) given by
\[
 A_{ij}=\frac{g_i[q_i(x_j)-q_i(u)]}{s_i g_j}.
\]
Its upper entries are bounded by \(Cr(x_j)/g_j\le C/b\) by the
gradient estimate. For \(j\le i\), we have \(g_i/g_j\le1\) and
\(M_{ij}=\mathbf 1_{\{i=j\}}\). The error from subtracting
\(q_i(u)\) is bounded by \(\sigma_i(u)/s_i\), since
\(|v_i(u)|\le\sigma_i(u)\). Hence \eqref{eq:eidecay} and
\eqref{eq:eianchor} give
\[
 |A_{ij}-\mathbf 1_{\{i=j\}}|
 \le C(D+e^{-cH^2}),\qquad j\le i .
\]
Let \(U\) have the same strictly upper entries as \(A\), ones on
the diagonal and zeros below. In the maximum absolute row-sum norm,
back substitution gives \(\|U^{-1}\|_\infty\le (1+C/b)^K\).
This bound is independent of \(H,\varepsilon_0\), because the
gradient estimate in \eqref{eq:eianchor} only used
\(D\le1\) and \eqref{eq:eiratio}. Therefore
\[
 \|U^{-1}(A-U)\|_\infty
 \le (1+C/b)^K(K+1)C'\bigl(D+e^{-cH^2}\bigr).
\]
Choose \(H\) large, then choose \(\varepsilon_0\) small so that
the right-hand side is less than one and the nondecreasing case
also applies. The matrix \(A\) would be invertible, contradicting
its rank bound.

Thus the corner cube receives at most \(K^2\) retained queries.
If \(\delta>h\), cover the part \(h<r(x)\le\delta\) by shells of
outer radii \(R=\delta,\delta/2,\ldots\) with \(R>h\).
Since \(Th^p\ge(\varepsilon_0/2)^p\), \eqref{eq:eishell} gives
\(O(TR^p)\) visits per shell. Summing the geometric series and
adding the central count and the exceptions proves the upper
bound in \eqref{eq:eivisits}, including \(\delta\le h\).

\subsection{The upper bound for higher powers}

For \(1<\gamma<\nu\), the initial design contains \(u\).
No post-initial query can satisfy
\(r(x_i)\le\exp(-C_2 T^{2\lambda})\) for sufficiently large \(C_2\).
Indeed, \(s_i\le Lr(x_i)\) by the observation at \(u\), and
\(\beta_i=0\), so such a query would contradict
\eqref{eq:eitails} and \eqref{eq:eifloor}.

Choose \(1<\alpha<\nu/\gamma\), set \(R_0=\delta\), and let
\(R_{j+1}=(\delta/2)(R_j/\delta)^\alpha\).
In the shell \(R_{j+1}<r(x)\le R_j\), \eqref{eq:eishell} bounds
the number of visits by
\[
 C\left(1+T\delta^{d(1-\gamma/\nu)}
 (R_j/\delta)^{d(1-\alpha\gamma/\nu)}\right).
\]
Since \(\log_2(\delta/R_j)=(\alpha^j-1)/(\alpha-1)\),
\(O(\log(2T))\) shells reach the inner radius. The second terms
sum geometrically or faster, proving \eqref{eq:eipower}.

Under either gap hypothesis, fix \(\delta\) small enough that the
term proportional to \(T\) in the upper bound is at most \(T/4\).
For fixed \(n_0\) and all sufficiently large \(T\), at least
\(T/2\) queries then incur regret at least \(bB\delta^\gamma\)
each. Boundedness of the gaps gives the matching upper bound.

\subsection{A matching lower bound for linear gaps}

The upper count forces many queries to have gaps bounded away
from zero. Among them there is a round with small width and
exponentially small maximal EI. A ball containing no previous
query would give a competing EI value.

\begin{proposition}[Coverage near the maximizer]\label{prop:eifrequency}
Under the assumptions of Theorem~\ref{thm:ei} for \(\gamma=1\),
there are constants \(A,C_3,C_4>0\), with the same parameter
dependence as in that theorem, such that if \(T\ge C_3(n_0+1)\)
and \(T\delta^p\ge C_4\), every open Euclidean ball of radius
\(l=(A\delta T^{-\lambda})^{1/\nu}\) contained in
\(Q\cap\{r\le\delta\}\) contains a query by time \(T\), possibly
one of the initial queries.
\end{proposition}

\begin{proof}
For the post-initial widths in decreasing order, we have
\(s_{[j]}\le C j^{-\lambda}\) by
\citet[Lem.~4.2 and Prop.~6.2]{vp}. Indeed, apply their separation
bound on the compact cube to \(k/\kappa^2\), whose widths are
\(s_i/\kappa\). Projecting out the initial observations can only
reduce the separation radii. The estimate is uniform in the
initial design, and \(s_i\le\kappa\) covers the first finitely many
ranks.

Assume \(T\ge C_3(n_0+1)\) with \(C_3\) sufficiently large.
The upper bound in \eqref{eq:eivisits} at a sufficiently small fixed
radius gives at most \(T/4\) post-initial visits within that radius.
The width estimate excludes at most another \(T/4\) rounds with
\(s_i>C'T^{-\lambda}\) for large fixed \(C'\). Thus at least
\(T/4\) post-initial rounds satisfy
\(g_i\ge q_0>0\) and \(s_i\le C'T^{-\lambda}\) for fixed \(q_0,C'\).

By Appendix~\ref{sec:eiexcept}, only a bounded number of post-initial
rounds can have \(g_i\le2\beta_i\). Increasing \(C_3\) if necessary,
choose one of the above rounds with \(g_i>2\beta_i\). Then
\eqref{eq:eidecay} and \(g_i/s_i\ge(q_0/C')T^\lambda\) give
\[
 \max_Q J_i\le\exp(-c_0T^{2\lambda})
\]
for some fixed \(c_0>0\).

Suppose an open ball as in the proposition contains no earlier query.
A bump of norm at most one supported in the ball gives
\(\sigma_i(y)\ge c l^\nu\) at its center \(y\) by
Appendix~\ref{sec:lower}. Since \(g(y)\le L\delta\), the lower
bound in \eqref{eq:eitails} yields
\[
 J_i(y)\ge c A\delta T^{-\lambda}
                 \exp(-CT^{2\lambda}/A^2)
           >\exp(-c_0T^{2\lambda}).
\]
First fix \(A\) so that \(C/A^2<c_0/2\).
With \(C_4=4^d A^{d/\nu}\), the condition \(T\delta^p\ge C_4\)
implies \(\delta\ge(C_4/T)^{1/p}\), so the last inequality holds
uniformly after increasing \(C_3\). This contradicts maximality.
\end{proof}

To finish the proof of Theorem~\ref{thm:ei}, consider the corner cube
\(Q\cap\{r\le\delta\}\) of side \(\delta\). Under the conditions
of Proposition~\ref{prop:eifrequency},
\[
 (\delta/l)^d=A^{-d/\nu}T\delta^p\ge4^d.
\]
Packing at least \(c(\delta/l)^d\) disjoint balls of radius \(l\)
in the cube gives \(N_T(\delta)+n_0\ge c'T\delta^p\), since each
ball contains a query. If either size condition fails, then
\(c'T\delta^p\le n_0+1\) for \(c'\le\min(1/C_3,1/C_4)\).

\subsection{Examples with exact interpolation}\label{sec:eiexamples}

\citet[Eq.~(13) and Thm.~3.3]{wangnugget} minimize \(-k(x,0)\)
on \([0,1]\) for a unit-variance Mat\'ern kernel of smoothness
\(5/2\), starting with the single observation at zero.
After reversing the sign, their objective has norm one and gap
\[
 1-(1+ax+a^2x^2/3)e^{-ax}=a^2x^2/6+O(x^4),
 \qquad a=\sqrt5/\ell ,
\]
where \(\ell\) is their length scale. The ratio of the gap to
\(x^2\) is bounded above and below by positive constants on
\((0,1]\), also by their Eq.~(22). Thus Theorem~\ref{thm:ei} with
\(\gamma=2\), \(B=\rho=1\) gives the linear-regret conclusion for
this example. Their Theorem~3.3 compares visits at a fixed threshold, but
their proof also gives \(N_T(\delta)=O(\log(2T)+T\delta^{1/5})\)
uniformly in \(\delta\). Fix \(s_0=1/2\) and let
\(n=N_{\rm out}(T;s_0)\le T\) in their notation.
For \(\delta<s_0\), sum their Eq.~(144) over the bands with
left endpoints \(a_j\le\delta\), counting at most three visits
per cell by their Lemma~B.16. The \(a_j\) double, so
\(\sum_{a_j\le\delta}a_j^{1/5}=O(\delta^{1/5})\).
Their Eq.~(143) and Lemma~B.19 bound the number of bands and the
visits below \(s_T\), respectively, by \(O(\log(2T))\).
For \(\delta\ge s_0\) the trivial bound \(T\) suffices.
Fixing the outer threshold keeps all constants independent of
the radius being counted.

More generally, for \(\nu>2\) take \(f=B k_u/(2\kappa)\) with
\(\kappa^2=k(x,x)\) and start at any prescribed \(u\).
After one observation \(m=f\), and the best observed value is
optimal. The gap is comparable to \(B\norm{x-u}_\infty^2\)
by integrating \(1-\cos(\omega\cdot(x-u))\) against the spectral
density, restricting to a small frequency ball for the lower bound.
Theorem~\ref{thm:ei} applies with \(\gamma=2\).

\paragraph{An exact interpolant after two queries.}
Take \(v=(1,\ldots,1)\), \(f=-Bk_v/(2\kappa)\) and first query
\(u=0\). As a function of squared distance \(z\), the Mat\'ern
kernel is a positive constant times
\[
 \int_0^\infty t^{\nu-1}\exp(-a^2t-z/(4t))\,dt .
\]
This follows by writing the spectral density as a gamma integral
and inverting the Gaussian Fourier transform. The kernel is positive
and strictly decreasing in \(z\). Restricting the integral to
\(1\le t\le2\) bounds the kernel difference below by a constant times
\(d-\norm{v-x}_2^2\ge\norm{x}_\infty\). Thus \(u\) maximizes \(f\)
and the theorem applies with \(\gamma=1\). After the first query,
\(m(x)=f(0)k(0,x)/\kappa^2\) and
\(\sigma(x)^2=\kappa^2-k(0,x)^2/\kappa^2\) both increase strictly
with distance from \(0\). Since EI is increasing in the mean and
nondecreasing in the standard deviation, its unique maximizer is
\(v\). From then on \(m=f\). The best observation has zero regret
throughout, while the sum of query losses grows linearly.

\section{Numerical comparison on the affine objective}\label{app:grid-ei}

We used \(d=\nu=2\), \(B=3\), \(\rho=1\) and the unit-variance
Mat\'ern kernel \(k(r)=(3r)^2 K_2(3r)/2\), where \(r\) is Euclidean
distance and \(K_2\) is the modified Bessel function of the second kind.
Both rules started from one exact evaluation. At every step we compared
the acquisition scores at all points of \(\{0,1/g,\ldots,1\}^2\),
including past points, using \(g=100\) in Figure~\ref{fig:queries}.
We updated the interpolant by Cholesky factorization with zero nugget.
For EI we compared log scores to avoid underflow, assigning score
\(-\infty\) to observed points. We took the lexicographically first
point within \(10^{-10}\) of the largest score on the respective scale.

After 15 additional queries, GP-UCB repeatedly selected the origin.
On this finite grid a repeated query leaves the interpolant and
uncertainty unchanged. EI selects unobserved points as
long as any remain. The grid comparison illustrates the locations
of these queries over a finite horizon. Corollary~\ref{cor:separation}
concerns maximization on the whole square.

Over \(10^3\) additional queries, GP-UCB and EI incurred cumulative losses
of \(8.46\) and \(789\) at \(g=50\), and \(9.11\) and \(722\) at \(g=200\)
(three significant digits). EI visited 166 of the 169 grid points in
\([0,1/4]^2\) at \(g=50\), compared with 254 of 2601 at \(g=200\).
At \(g=100\), starting at the center gave losses of \(9.59\) and \(729\),
and starting at the maximizer gave \(10.6\) and \(732\).
With the original start and grid, setting \(\rho=1/2\) or \(2\) gave
EI losses of \(745\) and \(744\).

To check the norm bound, let \(u(s)=1\) and \(z(s)=s-1/2\) on \([0,1]\).
Extend each beyond either endpoint by
\[
 \{v+(m+3v)t+(3m+9v/2)t^2\}e^{-3t},
\]
where \(v,m\) are its endpoint value and outward derivative and \(t\)
is the distance to the endpoint. The extension matches two derivatives.
Then \(F=-u\otimes u-z\otimes u-u\otimes z\) extends the objective.
With \(\widehat k(\omega)=8\pi\,3^4(9+|\omega|^2)^{-3}\) in the
Fourier convention with phase \(-i\omega\cdot x\), Plancherel and
restriction give
\[
 \norm f_{\HH}^2\le
 \frac{1}{8\pi\,3^4}\sum_{j=0}^3\binom3j 9^{3-j}
 \sum_{i=0}^j \binom ji
 \norm{\partial_1^i\partial_2^{j-i} F}_{L^2(\R^2)}^2
 =\frac{71491}{3072\pi}<9=B^2.
\]
The equality follows by integrating the polynomial times exponential
tails, using the even and odd symmetries of \(u\) and \(z\) about \(1/2\).

\end{document}